\documentclass[10pt,letterpaper]{article}
\usepackage{arxiv}
\usepackage[T1]{fontenc}
\usepackage[utf8]{inputenc}
\usepackage{microtype}
\usepackage[dvipsnames]{xcolor}
\usepackage{graphicx,booktabs}
\usepackage[numbers,sort&compress]{natbib}
\usepackage[font=small,labelfont=bf]{caption}
\usepackage[font=footnotesize,skip=3pt,subrefformat=parens]{subcaption}
\usepackage[hyphens]{url}
\usepackage{amsmath,amssymb,mathtools,amsthm}
\usepackage{algorithm,algorithmic}
\definecolor{linkblue}{rgb}{0.21,0.49,0.74}
\usepackage[breaklinks,colorlinks,allcolors=linkblue,hyperfootnotes=false]{hyperref}
\usepackage{tikz}
\usetikzlibrary{arrows.meta,positioning,calc}
\definecolor{ink}{HTML}{1A3042}
\definecolor{sea}{HTML}{087D72}
\definecolor{ochre}{HTML}{AD4F16}
\definecolor{mist}{HTML}{E2EFF7}
\definecolor{foam}{HTML}{DCF0EC}
\definecolor{sand}{HTML}{F9E8D5}
\definecolor{azure}{HTML}{245E9C}
\definecolor{iris}{HTML}{584984}
\definecolor{lilac}{HTML}{EDEAF6}
\definecolor{coral}{HTML}{D47C37}
\definecolor{slatebar}{HTML}{60788B}
\definecolor{ashbar}{HTML}{C8D4DC}
\newtheorem{proposition}{Proposition}
\newtheorem{corollary}{Corollary}
\newcommand{\Wait}{\textsc{Wait}}
\newcommand{\Prep}{\textsc{Prepare}}
\newcommand{\Resp}{\textsc{Response}}
\newcommand{\CC}{\textsc{CrossCredit}}
\newcommand{\TW}{\textsc{TurnWise}}
\newcommand{\E}{\mathbb{E}}
\newcommand{\one}{\mathbf{1}}
\newcommand{\Rwd}{\mathcal{U}}

\newcommand{\cov}{\operatorname{Cov}}
\tikzset{
 paper/.style={x=1cm,y=1cm,>=Stealth,text=ink,font=\sffamily\footnotesize,inner sep=0pt,line cap=round,line join=round},
 hd/.style={font=\sffamily\bfseries\small,anchor=west},
 subhd/.style={font=\sffamily\bfseries\footnotesize},
 note/.style={font=\sffamily\scriptsize,text=slatebar},
 ruleline/.style={draw=ashbar,line width=.47pt},
 flowline/.style={-{Stealth[length=1.6mm,width=1.3mm]},draw=ink,line width=.64pt},
 trace/.style={draw=slatebar,line width=.62pt},
}

\newsavebox{\preprintdiagram}
\AddToHook{env/tikzpicture/before}{\begin{lrbox}{\preprintdiagram}}
\AddToHook{env/tikzpicture/after}{%
  \end{lrbox}%
  \ifdim\wd\preprintdiagram>\linewidth
    \resizebox{\linewidth}{!}{\usebox{\preprintdiagram}}%
  \else
    \ifdim\wd\preprintdiagram<.60\linewidth
      \scalebox{1.20}{\usebox{\preprintdiagram}}%
    \else\usebox{\preprintdiagram}\fi
  \fi}
\AtBeginDocument{\raggedbottom}

\renewcommand{\shorttitle}{Look Back, Look Ahead}
\renewcommand{\headeright}{Preprint}
\renewcommand{\undertitle}{Preprint}
\title{Look Back, Look Ahead: Learning When to\\Prepare and Respond in Streaming Video}
\author{%
  {\normalfont\fontsize{10.95}{13.6}\selectfont
    Shiyue Zhang\textsuperscript{1,\textasteriskcentered}\quad
    Zhichao Huang\textsuperscript{2}\quad
    Changheng Cai\textsuperscript{2}\quad
    Song Ren\textsuperscript{2}\quad
    Yuan Fang\textsuperscript{2}}\\[5pt]
  {\normalfont\fontsize{10.95}{13.6}\selectfont
    Wenxi Wu\textsuperscript{2}\quad
    Chaoyang Zheng\textsuperscript{2}\quad
    Cheng Zhang\textsuperscript{1,3,\textdagger}\quad
    Hongsen Liu\textsuperscript{2,\textdagger}\quad
    Yuchen Wang\textsuperscript{2}}\\[10pt]
  {\normalfont\normalsize
    \textsuperscript{1}\,School of Mathematical Sciences, Peking University}\\[2pt]
  {\normalfont\normalsize
    \textsuperscript{2}\,JD.com\qquad
    \textsuperscript{3}\,Center for Statistical Science, Peking University}%
}
\date{}
\hypersetup{
  pdftitle={Look Back, Look Ahead: Learning When to Prepare and Respond in Streaming Video},
  pdfauthor={Shiyue Zhang, Zhichao Huang, Changheng Cai, Song Ren, Yuan Fang, Wenxi Wu, Chaoyang Zheng, Cheng Zhang, Hongsen Liu, Yuchen Wang},
  pdfkeywords={Streaming video, latent world models, temporal credit assignment}
}
\begin{document}
\maketitle
\begingroup
  \renewcommand{\thefootnote}{\textasteriskcentered}
  \footnotetext{\,Shiyue Zhang (\href{mailto:zhangshiyue@stu.pku.edu.cn}{\texttt{zhangshiyue@stu.pku.edu.cn}}).}
  \renewcommand{\thefootnote}{\textdagger}
  \footnotetext{\,Cheng Zhang (\href{mailto:chengzhang@math.pku.edu.cn}{\texttt{chengzhang@math.pku.edu.cn}}) and Hongsen Liu are the corresponding authors.}
\endgroup
\vspace{-16pt}
\suppressfloats[t]
\begin{abstract}
A streaming video assistant may need to prepare a tool seconds before a worker asks for it. To anticipate that need, we learn a short-horizon latent world model. It predicts three possible paths, each linking visual features and interaction states one, two and four seconds ahead. Our \emph{Look Back, Look Ahead} reader uses the history of each region to select which predictions matter now.
Learning when to prepare poses a second problem. The reward for starting early depends on the action that follows. Our policy gradient estimator, \CC{}, compares candidate decisions under each sampled next action. It averages the advantages over all one-to-one matchings of adjacent responses without additional policy samples. For fixed responses and surrounding actions, we derive a closed-form decomposition of the advantage variance that crossing removes. Across 3,507 training blocks, individual action effects account for 94.97\% of that variance.
On FuGIBench, \CC{} improves over \TW{} by 0.54 points (78.18 vs.\ 77.64) at equal sampling budgets with three pooled paths. With separate paths, the same frozen checkpoint scores 71.31 on OVO-Bench, 76.65 on StreamingBench and 52.27 on ProactiveVideoQA.
\end{abstract}

\section{Introduction}
\begin{figure}[t]
\centering
\begin{tikzpicture}[paper,
 outline/.style={draw=ink,line width=.60pt},
 pics/bench/.style={code={
  \fill[ashbar!23] (0,0) rectangle (3.25,2.04);
  \fill[ink!12] (.19,.14) rectangle (3.08,1.69);
  \filldraw[fill=sand!79,draw=ochre!50,line width=.42pt] (.14,.22) rectangle (3.03,1.78);
  \foreach \x/\y/\l in {.25/.44/.75,1.68/.52/1.14,.33/1.49/.8,2.29/1.52/.63,.33/1.38/.47,2.48/.62/.38,.51/.85/.92}{
   \draw[ochre!23,line width=.42pt] (\x,\y) .. controls ++(.21,.035) and ++(-.20,-.032) .. ++(\l,0);}
  \draw[ink,line width=.92pt] (1.51,.94)--(1.75,1.18) (1.51,1.18)--(1.75,.94);
  \draw[ashbar,line width=.38pt] (0,0) rectangle (3.25,2.04);}},
 pics/drill/.style={code={
  \path[outline,fill=ink] (.13,.34)--(.08,-.18)--(.38,-.18)--(.49,.31)--cycle;
  \path[outline,fill=azure] (.21,.24)--(.16,-.11)--(.31,-.11)--(.41,.24)--cycle;
  \path[outline,fill=ink] (.01,-.12)--(.45,-.12)--(.54,-.30)--(-.05,-.30)--cycle;
  \fill[sea!65] (0,-.25) rectangle (.46,-.20);
  \draw[ink,line width=1.2pt] (-.74,.49)--(-.34,.49);
  \path[outline,fill=slatebar] (-.41,.40)--(-.18,.33)--(-.18,.65)--(-.41,.58)--cycle;
  \filldraw[outline,fill=ink] (-.24,.31) rectangle (-.07,.67);
  \path[outline,fill=azure!88] (-.08,.29)--(-.08,.69)--(.55,.73)--(.69,.60)--(.69,.37)--(.52,.29)--cycle;
  \draw[white,line width=.70pt] (.34,.59)--(.54,.59) (.34,.51)--(.54,.51) (.34,.43)--(.54,.43);
  \fill[coral] (.01,.18) rectangle (.14,.29);}},
 pics/tape/.style={code={
  \path[outline,fill=sand] (-.75,-.21) rectangle (.16,-.04);
  \foreach \i in {0,...,6}{\draw[ink,line width=.45pt] (-.68+.095*\i,-.06)--++(0,-.07);}
  \draw[ink,line width=1pt] (-.75,-.04)--(-.75,-.26);
  \path[outline,fill=coral] (-.05,-.26)--(-.05,.13) arc[start angle=180,end angle=0,radius=.36]--(.67,-.26)--cycle;
  \fill[ink] (.31,.12) circle (.235);
  \draw[white,line width=.7pt] (.31,.12) circle (.136);
  \fill[ink] (-.05,-.26) rectangle (.67,-.20);}},
 pics/hand/.style={code={
  \path[outline,fill=sand!45!white] (-.18,1.45)--(-.24,.86)
   .. controls (-.40,.61) and (-.30,.13) .. (-.16,.10)
   .. controls (-.09,.08) and (-.06,.19) .. (-.11,.38)
   --(.02,.15) .. controls (.09,.02) and (.20,.07) .. (.18,.20)
   --(.28,.21) .. controls (.38,.24) and (.37,.55) .. (.34,.78)
   --(.24,1.45)--cycle;
  \draw[outline] (.18,.20)--(.14,.39) (.27,.22)--(.25,.43);
  \path[outline,fill=azure] (-.27,.85)--(.38,.85)--(.48,1.62)--(-.33,1.62)--cycle;
  \draw[white,line width=.85pt] (-.23,.96)--(.35,.96);}}]
\node[hd] at (0,3.34) {Observed video};
\node[hd] at (8.20,3.34) {Possible continuations};
\node[hd] at (13.46,3.34) {Assistant};
\draw[ruleline] (0,3.04)--(7.22,3.04) (8.20,3.04)--(16.28,3.04);
\foreach \x in {0,3.94}{
 \begin{scope}[shift={(\x,.58)}]
 \pic at (0,0) {bench};
 \clip (0,0) rectangle (3.25,2.04);
 \ifdim\x pt=0pt
  \pic[scale=.68] at (.57,.47) {tape};
  \begin{scope}[shift={(1.63,1.06)},rotate=-39]
    \path[outline,fill=coral] (-.063,.21) rectangle (.063,1.57);
    \path[outline,fill=sand] (-.063,.21)--(0,0)--(.063,.21)--cycle;
    \fill[ink] (-.025,.08)--(0,0)--(.025,.08)--cycle;
  \end{scope}
  \pic[rotate=-29,scale=.96] at (1.98,1.10) {hand};
 \else
  \pic[scale=.68] at (.57,.47) {tape};
  \pic[rotate=-65,scale=1.04] at (2.01,1.18) {hand};
  \draw[flowline,draw=azure] (1.37,1.41) to[bend left=14] (2.02,1.42);
 \fi
 \end{scope}}
\draw[flowline] (3.41,1.60)--(3.78,1.60);
\node at (1.625,.23) {Mark the board};
\node at (5.565,.23) {Reach across the bench};
\draw[dashed,slatebar] (7.71,.04)--(7.71,3.60);
\node[note,fill=white,inner sep=1.2pt] at (7.71,2.83) {now};
\draw[trace] (7.84,1.60)--(8.25,1.60);
\foreach \yy in {.48,1.60,2.66}{
 \draw[flowline,draw=slatebar] (8.25,1.60)|-(8.66,\yy);}
\pic[scale=.73] at (9.40,2.43) {drill};
\pic[scale=.75] at (9.40,1.51) {tape};
\draw[trace,fill=sand!70] (8.94,.20) rectangle (9.86,.76);
\draw[ink,line width=.9pt] (9.28,.37)--(9.52,.59) (9.28,.59)--(9.52,.37);
\foreach \yy/\scene/\act/\col in {2.66/Requests the drill/Hand it over/azure,1.60/Measures again/Keep it ready/sea,.48/Abandons the task/Cancel and wait/ochre}{
 \node[anchor=west] at (10.27,\yy) {\scene};
 \node[anchor=west,subhd,text=\col] at (13.46,\yy) {\act};}
\end{tikzpicture}
\caption{\textbf{Readiness before a request.} One reach admits several interpretations. Getting the drill ready now leaves the assistant free to hand it over, keep it in reserve or cancel preparation. The sketch illustrates possible decisions from the same observed prefix.}
\label{fig:teaser}
\end{figure}
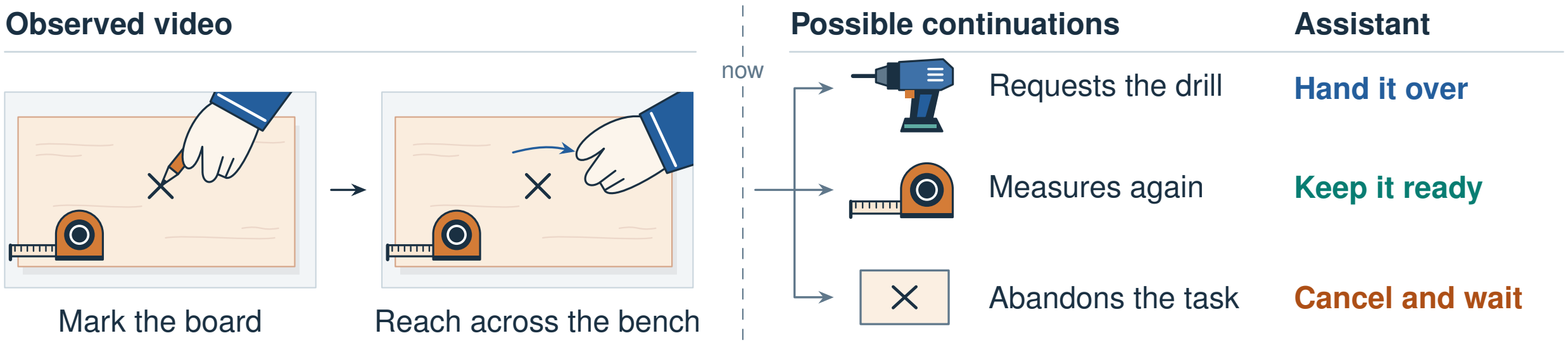

A worker marks a board and reaches across the bench (Figure~\ref{fig:teaser}). Offering a drill could interrupt a second measurement. Waiting for an explicit request could leave the worker idle. An assistant can get the drill ready while the worker measures and hand it over only when asked. This separates two decisions that streaming assistants often face together, \emph{when to prepare} and \emph{when to respond} \citep{fugi,evibridge}.

\paragraph{A world model for anticipation.}
The same reach could lead to another measurement or a request for the drill. EviBridge \citep{evibridge} connects recent and historical video features to a language model. To anticipate how the scene might unfold, we train a short-horizon \emph{latent world model} on top of visual features from V-JEPA~2 \citep{vjepa}. From recorded continuations it learns to predict future visual features along with the probabilities of waiting, preparing and responding. A single path links these predictions across time. A mixture of three paths lets the assistant consider several plausible continuations.

A mark on the board can indicate which tool will be needed in a few seconds. The moving hand may already reveal whether the worker is reaching for it. Our \emph{Look Back, Look Ahead} reader first relates each region to earlier observations. Each region then queries the world model's predictions, combining the probability of a path with the local evidence for a particular moment along it. The hand and the mark can thus direct attention to different futures.

\paragraph{Crediting an early decision.}
Reinforcement learning provides a natural way to optimize a sequence of decisions from interaction rewards \citep{streampro,turnwise}. \TW{} subtracts reward accrued before each turn. What happens \emph{after} that turn can still reverse the comparison. Preparing now and cancelling a second later can score below waiting now and preparing later. Both decisions changed, so the score difference alone cannot tell us whether it helped to start early.

\CC{} compares preparing and waiting under each sampled next action, then averages the differences. On recorded video with fixed prompts, we can reuse the same responses in every comparison. Even when the two actions have purely additive effects, a strong next action can make the first appear better. In our training data, individual action effects explain most of the variation in credit under random pairing.

We make three contributions.
\begin{itemize}
\item We learn a latent world model of visual and interaction dynamics and query it from local visual histories. With pooled forecasts, restoring history attention adds 0.31 points and restoring the forecast update adds 1.49 points in separate fixed-weight comparisons.
\item We show that crossing adjacent responses averages over all one-to-one matchings. We derive how the effects of individual actions and their interactions contribute to the variance this removes.
\item We transfer one FuGIBench checkpoint to three public benchmarks without further training. Its mean score exceeds ALIVE by 1.24 points.
\end{itemize}

\section{Related Work}
\paragraph{Proactive video assistants.}
VideoLLM-online and AURA process video as it arrives \citep{online,auravideo}. Dispider separates perception, decision and reaction \citep{dispider}. ALIVE learns when to speak \citep{alive}, while MMDuet2 and StreamPro train proactive policies with multi-turn or multi-level rewards \citep{mmduet2,streampro}. Preparation introduces a decision before the response. FuGIBench \citep{fugi} rewards sustained readiness before a handover and restraint when a request is withdrawn.

\paragraph{Latent world models.}
Predicting visual features lets a model anticipate changes without generating pixels. DINO-WM predicts the consequences of actions for planning \citep{dinowm}. In streaming video, Dreamcatcher uses discrepancies between predicted and observed features to select memories \citep{dreamcatcher}. We use forecasts to guide a decision \emph{before} the next observation arrives. Building on predictive visual evidence \citep{vjepa,evibridge} and mixture forecasting \citep{mdn}, we couple visual features and interaction states along each path. Each region can query a different path and horizon.

\paragraph{Credit across turns.}
\TW{} uses a prefix score to account for reward accrued before a decision \citep{turnwise}. Our algorithm, \CC{}, controls which action comes next. We combine counterfactual comparisons \citep{coma} and leave-one-out baselines \citep{rloo} with product-form estimation \citep{product} and conditional averaging \citep{rb}. Our variance formula separates the effect of the next action itself from its interaction with the current decision.

\section{Preliminaries}\label{sec:problem}
We train on FuGIBench tool handovers \citep{fugi} and transfer the frozen model to three public tasks (Section~\ref{sec:verify}).

\paragraph{Actions and persistence.}
At second $t$ the assistant sees the video prefix $X_{\le t}$. It can \Wait{}, get a tool ready (\Prep{}) or hand it over (\Resp{}). It specifies a tool when active. Silence preserves the last state and tool. An explicit \Wait{} cancels preparation.

\paragraph{Episode reward.}
For a handover at $\tau$, let $d$ count the uninterrupted seconds of preparation immediately before $\tau$. The preparation score is $P=\min(d,10)/10$. Recognition $R$ measures temporal intersection over union of predicted and reference responses, with zero for a wrong class or tool. On long waits and cancellations, $R$ measures class correctness. Silence $S$ is the fraction of reference waiting time spent in \Wait{}. The episode reward is
\begin{equation}\label{eq:reward}
 \Rwd=\tfrac12 R+\tfrac12 B,\quad B=
 \begin{cases}
 H(P,S)&\text{handover},\\ S&\text{otherwise},
 \end{cases}
\end{equation}
where $H(P,S)=2PS/(P+S)$ and $H(0,0)=0$.

\begin{table}[t]
\caption{\textbf{Getting the drill ready for a handover at 10\,s.} The assistant is initially waiting. Each pair of rows fixes the action at 9\,s to isolate the effect of preparing one second earlier.}
\label{tab:two}
\centering\small
\begin{tabular*}{\columnwidth}{@{\extracolsep{\fill}}llrr@{}}
\toprule
At 8\,s & At 9\,s & Continuous prep. & $P$\\\midrule
\Wait{} & \Wait{} & 0\,s & 0.00\\
\Prep{} & \Wait{} & 0\,s & 0.00\\\midrule
\Wait{} & \Prep{} & 1\,s & 0.10\\
\Prep{} & \Prep{} & 2\,s & \textbf{0.20}\\\bottomrule
\end{tabular*}
\end{table}

\paragraph{Holding the next action fixed.}
Comparing rows 2 and 3 of Table~\ref{tab:two} gives $0.00-0.10=-0.10$ for starting early. But row 2 also cancels preparation at 9\,s. Within each pair of rows only the first action changes. Starting early then either ties (rows 1--2) or helps (rows 3--4). Section~\ref{sec:cross} uses both comparisons to assign credit.

\begin{figure}[t]
\centering
\begin{tikzpicture}[paper,
 stage/.style={font=\sffamily\scriptsize,anchor=west},
 tag/.style={font=\sffamily\bfseries\footnotesize,anchor=west},
 hist/.style={draw=azure,line width=.8pt},
 fut/.style={draw=sea,line width=.8pt}]
\node[hd] at (0,8.68) {(a)\enspace Encoding the observed prefix};
\node[hd] at (8.82,8.68) {(b)\enspace Look Ahead};
\node[note,anchor=east] at (16.26,8.68) {Policy reward};
\draw[ruleline] (0,8.37)--(8.15,8.37) (8.82,8.37)--(16.26,8.37);
\node[tag,text=azure] at (2.44,7.91) {Look Back};
\node[note,anchor=east] at (7.82,7.91) {Token loss + reward};
\fill[mist] (2.44,6.69) rectangle (7.82,7.56);
\node[align=left,anchor=west] at (2.65,7.13) {History attention\\[-1pt]and gated residual};
\foreach \i in {0,...,5}{
 \fill[azure!30] (5.63+.28*\i,6.94) rectangle ++(.205,.37);}
\fill[azure] (6.19,6.94) rectangle ++(.205,.37);
\draw[hist] (5.73,7.34) to[bend left=26] (6.29,7.34) to[bend left=24] (7.13,7.34);
\node[font=\small,text=azure] at (7.53,7.12) {$b_r$};
\node[align=center,subhd] at (.80,6.65) {Video prefix};
\foreach \i in {0,1,2}{
 \begin{scope}[shift={(\i*.27,5.64-\i*.125)}]
 \filldraw[draw=slatebar,fill=white,line width=.6pt] (.08,0) rectangle (1.04,.71);
 \fill[mist] (.14,.06) rectangle (.98,.65);
 \draw[trace] (.18,.16)--(.48,.44)--(.67,.30)--(.92,.54);
 \fill[azure] (.32+.13*\i,.48) circle (.067);
 \end{scope}}
\node at (.81,5.06) {$X_{\le t}$};
\node[note] at (.81,4.65) {V-JEPA 2};
\node at (.81,4.32) {$x_{1:N_t}$};
\draw[trace] (1.62,5.90)--(1.99,5.90);
\fill[ink] (1.99,5.9) circle (.045);
\draw[flowline,draw=azure] (1.99,5.9)|-(2.37,7.12);
\draw[flowline,draw=sea] (1.99,5.9)|-(2.37,4.66);
\node[tag,text=sea] at (2.44,6.15) {Latent world model};
\node[note,anchor=east] at (7.82,6.15) {Path loss};
\node[note,anchor=west] at (2.44,5.62) {Path prior};
\foreach \x/\h in {4.24/1,5.655/2,7.07/4}{
 \node[note] at (\x,5.62) {$+\h$\,s};}
\foreach \k/\y in {1/5.14,2/4.59,3/4.04}{
 \node[text=sea] at (2.91,\y) {$\pi_{\k}$};
 \foreach \x/\h in {4.24/1,5.655/2,7.07/4}{
  \fill[foam] (\x-.65,\y-.23) rectangle ++(1.3,.46);
  \node at (\x,\y) {$\mu_{\k,\h},\rho_{\k,\h}$};}}
\draw[fut] (5.005,4.36) rectangle ++(1.3,.46);
\node[note] at (5.13,3.46) {Each path predicts visual features and state probabilities.};
\draw[flowline,draw=azure] (7.82,7.12)--(9.1,7.12);
\draw[flowline,draw=sea] (7.76,4.59)--(9.10,4.59);
\node[font=\sffamily\bfseries\footnotesize,text=azure] at (9.68,7.12) {Query};
\node[font=\sffamily\bfseries\footnotesize,text=sea] at (9.68,4.59) {Keys};
\node[note] at (9.68,4.22) {9 slots};
\draw[flowline,draw=azure] (10.23,7.12)-|(11.70,6.29);
\draw[flowline,draw=sea] (10.18,4.59)-|(11.70,5.17);
\node[subhd,anchor=west] at (8.80,5.97) {Local score};
\node[anchor=west] at (8.80,5.47) {$+\;\log\pi_k$};
\draw[flowline] (10.57,5.72)--(11.02,5.72);
\foreach \i/\row in {0/{31,12,10},1/{18,95,52},2/{22,44,17}}{
 \foreach \w [count=\j from 0] in \row {
  \fill[sea!\w] (11.13+.40*\j,5.91-.36*\i) rectangle ++(.35,.30);}}
\node[note] at (11.70,4.19) {Weights $\alpha_{rkh}$};
\draw[flowline] (12.36,5.73)--(13.18,5.73);
\node[align=center] at (13.98,5.73) {Weighted\\sum};
\draw[flowline,draw=sea] (8.45,4.59)--(8.45,3.76)--(13.98,3.76)--(13.98,5.13);
\node[anchor=north,text=sea] at (12.42,3.61) {Values $v_{kh}$};
\draw[flowline] (13.98,6.24)--(13.98,6.86);
\node[anchor=west,note] at (14.17,6.52) {Gate \& cap};
\draw[flowline,draw=azure] (8.47,7.12)--(8.47,7.83)--(13.98,7.83)--(13.98,7.39);
\node[fill=white,inner sep=2pt,text=azure] at (11.5,7.83) {History residual $b_r$};
\draw[ink,line width=.7pt] (13.98,7.12) circle (.19);
\node at (13.98,7.12) {$+$};
\draw[flowline] (14.19,7.12)--(15.41,7.12);
\node[above=2pt] at (14.79,7.12) {$b'_r$};
\node[align=center,subhd] at (15.92,7.12) {Policy};
\draw[ruleline] (0,3.02)--(16.26,3.02);
\node[hd] at (0,2.62) {(c)\enspace CrossCredit};
\node[note,anchor=east] at (16.26,2.62) {Training only};
\node[anchor=west] at (.02,1.92) {Four replies per turn};
\foreach \ii in {1,2,3,4}{
 \fill[azure!17] (.35+.51*\ii,1.15) rectangle ++(.45,.42);
 \node at (.575+.51*\ii,1.36) {$\ii$};
 \fill[foam] (.35+.51*\ii,.38) rectangle ++(.45,.42);
 \node at (.575+.51*\ii,.59) {$\ii$};}
\node[text=azure] at (.35,1.36) {$t$};
\node[text=sea] at (.35,.59) {$t{+}1$};
\draw[flowline] (3.09,1.1)--(4.85,1.1);
\node[note] at (3.95,1.42) {Score pairs};
\foreach \i in {1,...,4}{
 \foreach \j in {1,...,4}{
  \def\shade{ashbar!34}
  \ifnum\i=2\def\shade{azure!25}\fi
  \ifnum\j=3\def\shade{sea!25}\fi
  \ifnum\i=2\ifnum\j=3\def\shade{ochre}\fi\fi
  \fill[\shade] (4.66+.46*\j,2.02-.46*\i) rectangle ++(.423,.42);}}
\fill[white] (6.255,1.31) circle (.063);
\draw[flowline,draw=azure] (7.08,1.31)--(7.74,1.31);
\draw[flowline,draw=sea] (6.25,.12)--(6.25,.015)--(7.43,.015)--(7.43,.54)--(7.74,.54);
\node[anchor=west,subhd] at (7.87,1.95) {Average, then compare};
\node[anchor=west,text=azure] at (7.87,1.31) {Row $2$};
\node[anchor=west,text=sea] at (7.87,.54) {Column $3$};
\node[anchor=west] at (9.56,1.31) {$A_t^2=C(M\mathbf{1}/n)_2$};
\node[anchor=west] at (9.56,.54) {$A_{t+1}^3=C(M^\top\mathbf{1}/n)_3$};
\draw[flowline] (12.84,1.31)-|(13.29,1.04)--(13.89,1.04);
\draw[trace] (12.84,.54)-|(13.29,1.04);
\node[align=left,anchor=west,subhd] at (14.07,1.04) {Update the\\forecast reader};
\end{tikzpicture}
\caption{\textbf{Anticipation and credit assignment.} (a) We train Look Back on observed evidence and the world model on complete paths. Each row spans three horizons. (b) A region queries all nine slots. The shading illustrates the attention of one query. The policy also receives native video tokens and the instruction. (c) With the history model and world model frozen, each reward contributes to two comparisons. The marked cell $M_{23}$ enters row 2 and column 3. $C$ subtracts the mean of the other candidates.}
\label{fig:model}
\end{figure}
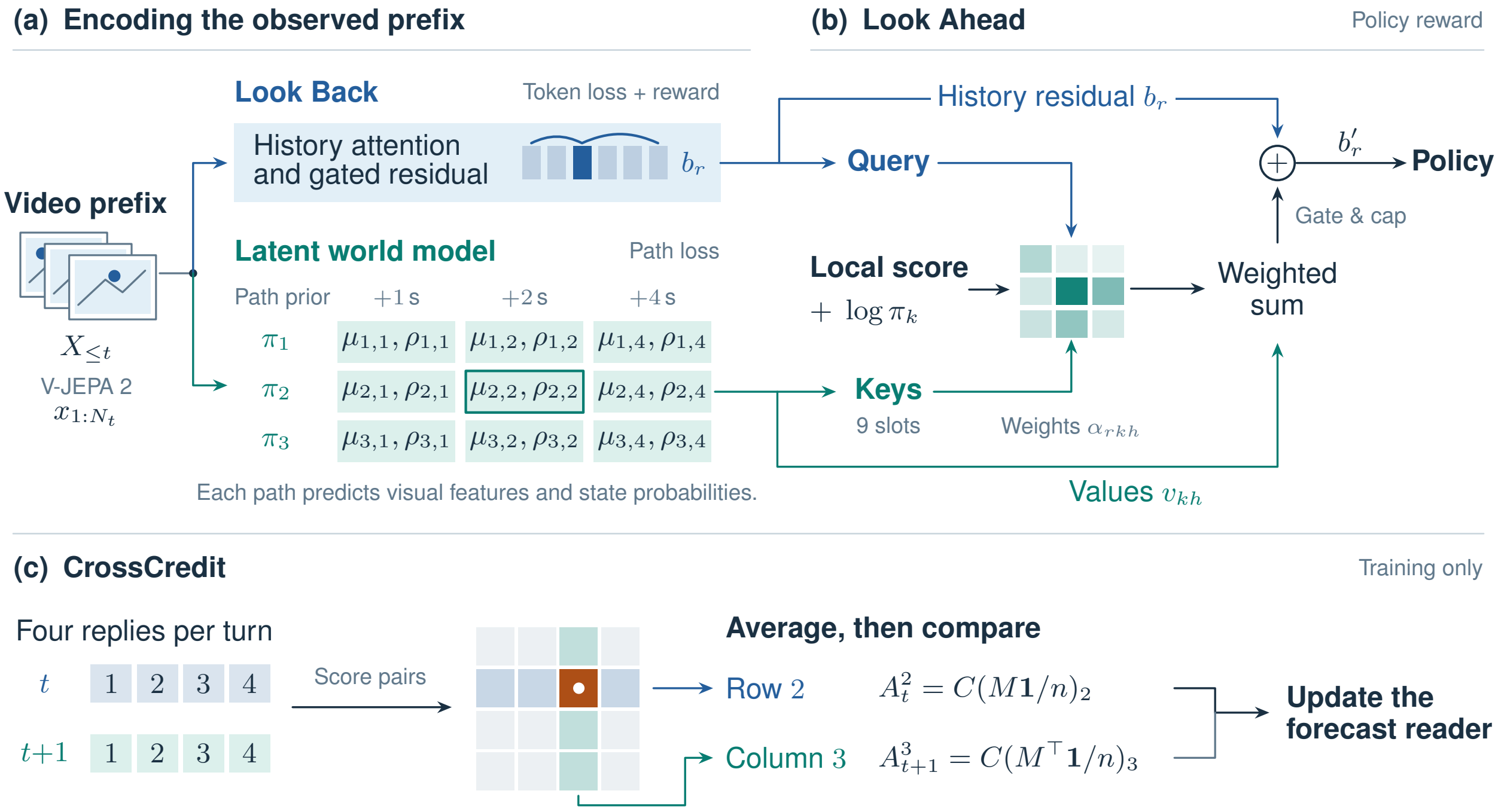

\section{Method}\label{sec:method}
Figure~\ref{fig:model} separates two kinds of alternatives. The world model predicts $K=3$ paths that the scene may follow. To train the reader, we sample $n=4$ possible replies at each turn and compare their rewards on the same recorded video.

\subsection{A latent world model for streaming decisions}\label{sec:reader}
At time $t$, V-JEPA~2 \citep{vjepa} extracts visual features $x_{1:N_t}$ from the observed prefix $X_{\le t}$. Two modules read these features in parallel. One relates the hand to the earlier mark on the board. The other forecasts what may happen next.

\paragraph{Look Back.}
A visual bridge adds time, location and type embeddings to each projected feature \citep{evibridge}, giving $b_r^0$ for region $r$. Let $q_r^b,k_r^b,v_r^b$ be linear projections of $\mathrm{LN}(b_r^0)$. Each region attends to the available observations, including itself,
\begin{equation}\label{eq:history}
 \beta_{rs}=\operatorname{softmax}_s\!\left((q_r^b)^\top k_s^b/\sqrt{d_q}\right),
 \qquad b_r=b_r^0+\eta_b g_r^b W_b\sum_s\beta_{rs}v_s^b .
\end{equation}
The input embeddings supply the timing information. The sigmoid gate $g_r^b$ sets how much history to add at region $r$, $\eta_b$ scales the update and $d_q=64$ is the query width.

\paragraph{Three paths through the next four seconds.}
The world model encodes the prefix with time and location information. A pooled encoding gives path probabilities $\pi_k$ by softmax. Each path $k$ spans all three horizons $h\in\{1,2,4\}$ seconds. A learned query for $(k,h)$ attends to the encoded prefix and predicts a visual feature $\mu_{kh}$ and a distribution $\rho_{kh}$ over \Wait{}, \Prep{} and \Resp{} at $t+h$. We predict all nine pairs directly from the prefix. Each row of the grid in Figure~\ref{fig:model} represents one possible continuation, with a single probability $\pi_k$ shared across the row.

\paragraph{Learning paths from one continuation.}
Training reveals one continuation, with standardized visual features $z_h$ and reference states $s_{t+h}$, but no path label. To score how well path $k$ explains it, we assume conditional independence of the targets given $k$ and the prefix. We use $p^z_{kh}=\mathcal N(\mu_{kh},\sigma_z^2 I)$ for vision and $\rho_{kh}$ for the interaction state. With masks $m_h^z,m_h^s$ for available targets, the path log likelihood is
\begin{equation}\label{eq:joint}
 \ell_k=\sum_h\big[m_h^z\log p^z_{kh}(z_h)+m_h^s\log\rho_{kh}(s_{t+h})\big].
\end{equation}
The visual error enters the loss as $\|z_h-\mu_{kh}\|^2/(2\sigma_z^2)$, so the shared variance controls its weight relative to the state prediction. We first score each \emph{whole path}, then marginalize the unknown path index. The resulting loss is
\begin{equation}\label{eq:mix}
 \mathcal L_{\rm pred}=-\log\sum_{k=1}^K\pi_k\exp(\ell_k).
\end{equation}
This loss trains the world model's encoder, forecast queries and heads for path probabilities, visual features and states. The posterior probability $\gamma_k\propto\pi_k\exp(\ell_k)$ weights the gradient of $-\ell_k$ at every horizon. A handover at four seconds can therefore change how much path $k$ learns from the first second (Appendix~\ref{app:forecast}).

\paragraph{Dependence across horizons.}
Let $A$ denote preparation at $t+1$ and $B$ a response at $t+4$, with probabilities $p_k^A,p_k^B$ on path $k$. By conditional independence within a path,
\begin{equation}\label{eq:pathcov}
 \cov(\one_A,\one_B\mid X_{\le t})=\cov_{k\sim\pi}(p_k^A,p_k^B).
\end{equation}
With one path this covariance is zero. With several, it can be positive if paths that favor early preparation also favor a later response. Appendix~\ref{app:forecast} derives Eq.~\eqref{eq:pathcov} and measures how the fitted predictions differ.

\paragraph{Look Ahead.}
At decision time only the prefix is available, so the reader uses $\pi_k$ in place of the training posterior $\gamma_k$. It combines each visual forecast and state distribution with a path, time and type embedding $e_{kh}$ to form a slot
\[
 u_{kh}=F_{\rm vis}(\mu_{kh})+W_{\rm state}\rho_{kh}+e_{kh}.
\]
Standard linear projections of normalized tokens give a query $q_r$ from each $b_r$ in Eq.~\eqref{eq:history} and a key $\kappa_{kh}$ and value $v_{kh}$ from each slot. Over the nine slots, the attention weights are
\begin{equation}\label{eq:attention}
 \alpha_{rkh}=\operatorname{softmax}_{(k,h)}
 \left(\underbrace{\log\pi_k}_{\text{path prior}}+
 \underbrace{q_r^\top\kappa_{kh}/\sqrt{d_q}}_{\text{local match}}\right).
\end{equation}
Every region starts with the same path prior. If path 1 is twice as likely as path 2, the hand can still favor path 2 at a given horizon when its local match exceeds that of path 1 by more than $\log 2$. Appendix~\ref{app:arch} derives this weighting from a KL-regularized objective.

A sigmoid gate $g_r$ controls the update to each observed token. We bound its magnitude by $\lambda\|b_r\|$,
\begin{equation}\label{eq:cap}
 \delta_r=W_{\rm out}\sum_{k,h}\alpha_{rkh}v_{kh},
 \qquad b'_r=b_r+\lambda g_r\,\delta_r
 \min\!\left(1,\frac{\|b_r\|}{\|\delta_r\|+\epsilon}\right).
\end{equation}
Let $\theta$ denote the forecast reader's trainable parameters, including its slot projections, attention, gate and output projection. The language model $p_{\rm LM}$ combines the updated tokens $B'_t(\theta)=(b'_r)_r$ from Eq.~\eqref{eq:cap} with native video tokens $Z_t$ and instruction $I_t$. This gives $p_{\theta,t}(\cdot)=p_{\rm LM}(\cdot\mid Z_t,B'_t(\theta),I_t)$. For $Y_t\sim p_{\theta,t}$, $f_t$ extracts a state and optional tool. Silence preserves the previous decision (Section~\ref{sec:problem}).

\paragraph{Learning objectives and readout.}
We train the bridge (including Look Back and its gate) and language adapters on observed video with token cross-entropy followed by episode reward. We fit the world model separately with Eq.~\eqref{eq:mix}. We then freeze all weights except $\theta$. Updating the reader changes the policy through $B'_t(\theta)$. We maximize the expected reward over $T$ turns,
\begin{equation}\label{eq:episode}
 J(\theta)=\E_\theta[\Rwd(a_{1:T})],\qquad a_t=f_t(Y_t).
\end{equation}
\CC{} assigns credit for the episode reward in Eq.~\eqref{eq:reward} to individual decisions (Section~\ref{sec:cross}). The learned reader parameters $\theta^\star$ and the frozen weights together define the checkpoint. Training keeps paths separate. At inference, \emph{MeanRead} replaces each path's content at horizon $h$ with $\sum_k\pi_k(\mu_{kh},\rho_{kh})$ before projection, retaining the nine slot codes and path priors.

\subsection{\CC{} for adjacent decisions}\label{sec:cross}
One reward covers all $T$ decisions. The benefit of preparing now depends on what the assistant does next. We sample $n=4$ responses independently at each turn and join equal-index draws into tracks. After warmup, \TW{} \citep{turnwise} subtracts a prefix score $U_{i,t-1}$ from the reward of track $i$, extending the last prefix state to the end. Each response remains paired with just one next action.

\paragraph{Crossing responses.}
Recorded video and prompts that omit earlier replies let us exchange responses without changing later inputs. Starting at turn 1 or 2 with equal probability, we group consecutive turns in pairs. For each pair, draw a uniform track $b$ for the outside actions. Score every combination of draws $i,j$,
\begin{equation}\label{eq:matrix}
 M_{ij}=\Rwd(a^b_{<t},a_t^i,a_{t+1}^j,a^b_{>t+1}).
\end{equation}
Eight responses yield sixteen scores. An unpaired endpoint varies only its own action (Algorithm~\ref{alg:credit}).

\paragraph{Comparing like with like.}
Within a column, each row faces the same next action. Subtract the mean of the other rows, $C(v)_i=v_i-\sum_{\ell\ne i}v_\ell/(n-1)$, then average over columns. By linearity, the two turns receive
\begin{equation}\label{eq:loo}
 A_t=C(M\one/n),\qquad A_{t+1}=C(M^\top\one/n).
\end{equation}
For example, write $W$ for waiting and $P$ for preparing. Order both axes as $(W,P)$. Table~\ref{tab:two} gives the preparation scores $M^P$ and the credit $A_8^P$ for preparing at 8\,s,
\[
 \begin{aligned}
 M^P&=\begin{pmatrix}0&0.10\\0&0.20\end{pmatrix},\\
 A_8^P&=\tfrac12[(0-0)+(0.20-0.10)]=0.05.
 \end{aligned}
\]
The first difference is zero because waiting at 9\,s cancels either start. The second is $0.10$ because preparing at 9\,s preserves the extra second. Writing $PW$ for preparing then waiting, the rules compare the following entries.
\begin{center}
\small
\begin{tabular*}{\columnwidth}{@{\extracolsep{\fill}}lll@{}}
\toprule
Rule & Paired scores & Credit at 8\,s\\\midrule
Diagonal & $PP-WW$ or $PW-WP$ & $0.20$ or $-0.10$\\
Solo & $PW-WW$ or $PP-WP$ & $0$ or $0.10$\\
\CC{} & Mean of both Solo contrasts & $0.05$\\\bottomrule
\end{tabular*}
\end{center}
For a fixed ordering, Diagonal uses $C((M_{ii})_i)$. Solo uses $C(M_{\cdot J})$ for one shared next action $J$. \CC{} averages the $n$ Solo vectors, one per column. Transposing $M$ yields the second-turn rule.

\paragraph{Updating the reader.} Training uses the full reward in Eq.~\eqref{eq:reward}. We weight the replay loss $-\log\tilde p_{\theta,t}(y_t^i)$ by the fixed advantage $A_t^i$. The tilde distinguishes the sampling distribution, which rescales logits by temperature and renormalizes on retained tokens, from the full policy $p_{\theta,t}$. A KL penalty keeps the full policy close to a frozen reference policy (Appendix~\ref{app:credit}).

\subsection{Averaging over matchings and decomposing variance}\label{sec:pair}
Condition on the responses, outside actions, reward matrix and response gradients, collectively denoted by $\mathcal F$. A uniform permutation $\sigma$ matches row $i$ to column $\sigma(i)$. Apply $C$ to the matched scores at each turn and restore the original response order. Denote the stacked advantages by $A^\sigma$ and those of Eq.~\eqref{eq:loo} by $A^\times$.

\begin{proposition}[Averaging over matchings]\label{prop:rb}
Let $G_\sigma,G_\times$ be the same linear combination of the respective advantages, with coefficients fixed given $\mathcal F$ (e.g., one gradient coordinate). Then
\begin{equation}\label{eq:pairmean}
 G_\times=\E_\sigma[G_\sigma\mid\mathcal F]=\frac1{n!}\sum_\sigma G_\sigma.
\end{equation}
If second moments are finite, varying the sampled pools and outside actions gives
\begin{equation}\label{eq:pairvariance}
 \operatorname{Var}(G_\sigma)-\operatorname{Var}(G_\times)
 =\E[\operatorname{Var}_\sigma(G_\sigma\mid\mathcal F)].
\end{equation}
\end{proposition}
Each cell occurs in $(n-1)!$ of the $n!$ matchings. Each column thus receives weight $1/n$ and each alternative row weight $1/(n-1)$, giving
\[
 \frac1{n!}\sum_\sigma A_{t,i}^\sigma
 =C(M\one/n)_i
 =\frac{\sum_j\sum_{\ell\ne i}(M_{ij}-M_{\ell j})}{n(n-1)} .
\]
The column argument is identical. Linearity and total variance give the claim. In our example $(0.20-0.10)/2=0.05$. At $n=4$, sixteen scores average all 24 matchings exactly.

\paragraph{Two sources of pairing variance.}
Write $M_{ij}=\mu+r_i+c_j+E_{ij}$, where $\mu$ is the grand mean, $r,c$ are centered row and column means and $E$ has zero row and column sums. Comparing two actions under the same next decision cancels $c_j$,
\[
 M_{ij}-M_{\ell j}=r_i-r_\ell+E_{ij}-E_{\ell j}.
\]
Averaging over $j$ also cancels the interaction. For a rule with aligned advantages $A$, average their conditional variances,
\begin{equation}\label{eq:pairV}
 V=\frac{1}{2n}\E\big[\|A-\E[A\mid\mathcal F]\|^2\mid\mathcal F\big].
\end{equation}
Equation~\eqref{eq:pairV} centers each rule at its own mean.

\begin{proposition}[Sources of credit variance]\label{prop:parts}
Fix the outside actions and let $n\ge2$. Draw a uniform matching for Diagonal. For Solo, draw a shared column and a shared row uniformly for the first and second turns, respectively. Then
\begin{equation}\label{eq:closed}
\begin{aligned}
 V_{\rm diag}&=\underbrace{\frac{n(\|r\|^2+\|c\|^2)}{2(n-1)^2}}_{\text{main effects}}
 +\underbrace{\frac{n-2}{(n-1)^3}\|E\|_F^2}_{\text{interaction}},\\
 V_{\rm solo}&=\frac{\|E\|_F^2}{(n-1)^2},\qquad V_\times=0 .
\end{aligned}
\end{equation}
\end{proposition}
The decomposition is orthogonal (Appendices~\ref{app:decomp} and~\ref{app:solo}). For an additive reward, $E=0$, so Solo is exact even when Diagonal varies. For a pure interaction, $r=c=0$, Solo has the larger variance. More generally, subtracting the two expressions gives
\[
 V_{\rm solo}<V_{\rm diag}\;\Longleftrightarrow\;
 \|E\|_F^2<\tfrac{n(n-1)}{2}(\|r\|^2+\|c\|^2).
\] Section~\ref{sec:replay} measures both terms on the same draws.

For \TW{}, the standard deviation of the episode rewards can change with the matching. Normalization and clipping can break the linearity used in Proposition~\ref{prop:rb}. We can still characterize the variation directly.

\begin{corollary}[Sensitivity of \TW{}]\label{cor:tw}
Recompute prefix scores, normalization and clipping for each matching $\sigma$. Let $A_{\rm TW}^\sigma$ be the resulting advantages in the original response order and $\bar A_{\rm TW}$ their average over matchings. Then
\[
 V_{\rm TW}=\frac{1}{2n\,n!}\sum_\sigma
 \|A_{\rm TW}^\sigma-\bar A_{\rm TW}\|^2\ge V_\times=0.
\]
The inequality is strict exactly when two matchings yield different aligned advantages.
\end{corollary}
In Table~\ref{tab:two} the prefix at 8\,s is common. Using $P$ alone, the two matchings give normalized credit of approximately $+0.71$ and $-0.71$ for the same early preparation (Appendix~\ref{app:tw}). The raw \CC{} credit stays at $0.05$. This comparison concerns sensitivity to pairing. Proposition~\ref{prop:rb} does not equate the expected updates of the two optimizers.

\subsection{From local credit to the episode objective}\label{sec:target}
Proposition~\ref{prop:rb} holds the sampled responses fixed. We now average over them to relate Eq.~\eqref{eq:loo} to the gradient of $J(\theta)$ in Eq.~\eqref{eq:episode}. For a fixed video, let $Q_t(y)=\E[\Rwd\mid Y_t=y]$ be the expected reward when the assistant replies $y$ at turn $t$. Assume independent draws from $p_{\theta,t}$ across turns and tracks, fixed prompts and action maps, and independent choices of partitions and outside indices. Conditioning on $Y_t^i=y$ leaves expected score $Q_t(y)$ in row $i$ and $J(\theta)$ in every other row. Thus
\begin{equation}\label{eq:conditional}
 \E[A_t^i\mid Y_t^i=y]=Q_t(y)-J(\theta).
\end{equation}

\begin{table*}[t]
\centering\small\setlength{\tabcolsep}{4pt}
\caption{\textbf{Preparation and restraint on FuGIBench.} All scores are on a 100-point scale. Recognition ($R$), silence ($S$) and Overall average 1,000 episodes. Preparation ($P$) averages 600 targets. Both credit rules start from the same parent with equal sampling budgets. The last two rows share weights. Only MeanRead pools paths. EviBridge is a published reference. Bold marks the highest value in each column.}
\label{tab:main}
\begin{tabular*}{\textwidth}{@{\extracolsep{\fill}}llrrrr@{}}
\toprule
System & Reader and evaluation & Recognition $R$ & Preparation $P$ & Silence $S$ & Overall\\\midrule
EviBridge \citep{evibridge} & E-RecentHist &74.06&20.77&89.52&64.48\\\midrule
8B (ours) & Parent &80.70&48.12&\textbf{96.02}&77.10\\
& \TW{} &81.28&50.23&94.62&77.66\\
& \CC{} &81.57&52.37&93.41&77.95\\
& \CC{} + MeanRead &\textbf{81.99}&\textbf{52.40}&93.44&\textbf{78.18}\\\bottomrule
\end{tabular*}
\end{table*}

Multiply Eq.~\eqref{eq:conditional} by $\nabla_\theta\log p_{\theta,t}(Y_t^i)$ and average. With fixed support and valid differentiation under the expectation, this score has mean zero, so the baseline $J(\theta)$ drops out. Summing over turns gives the episode policy gradient,
\begin{equation}\label{eq:target}
 \E\!\left[\sum_{t=1}^T\frac1n\sum_{i=1}^n
 A_t^i\nabla_\theta\log p_{\theta,t}(Y_t^i)\right]=\nabla_\theta J(\theta).
\end{equation}
Diagonal and Solo have the same expectation under these assumptions. Crossing removes pairing variance at fixed draws while preserving this gradient in expectation. Equation~\eqref{eq:target} assumes on-policy replay with $p_{\theta,t}$. Temperature scaling, truncation, KL regularization and retries can change the expected update (Appendix~\ref{app:target}).

\subsection{Training-free transfer from one checkpoint}\label{sec:verify}
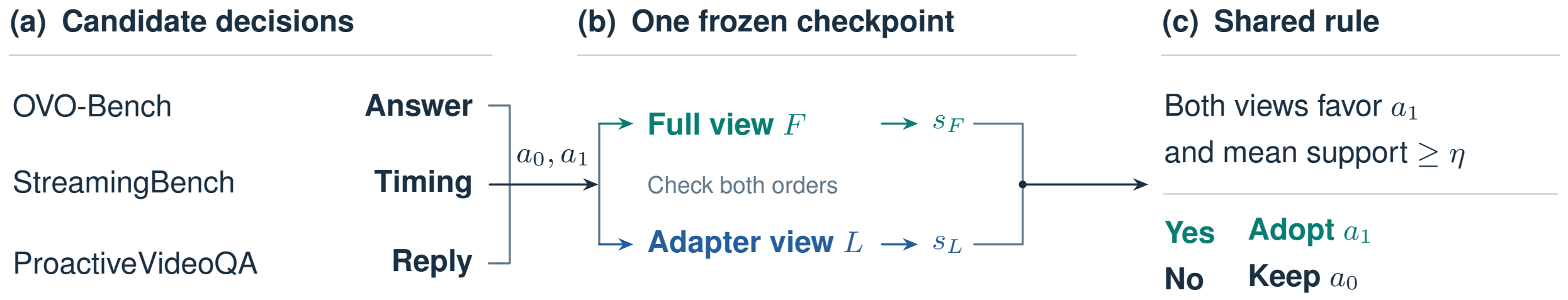
\begin{figure}[t]
\centering
\begin{tikzpicture}[paper]
\node[hd] at (0,2.99) {(a)\enspace Candidate decisions};
\node[hd] at (5.97,2.99) {(b)\enspace One frozen checkpoint};
\node[hd] at (12.11,2.99) {(c)\enspace Shared rule};
\draw[ruleline] (0,2.66)--(5.07,2.66) (5.97,2.66)--(11.21,2.66) (12.11,2.66)--(16.29,2.66);
\foreach \y/\task/\choice in {2.13/OVO-Bench/Answer,1.30/StreamingBench/Timing,.47/ProactiveVideoQA/Reply}{
 \node[anchor=west] at (.03,\y) {\task};
 \node[anchor=east,subhd] at (4.88,\y) {\choice};}
\draw[trace] (5.04,2.13)--(5.26,2.13)--(5.26,.47)--(5.04,.47);
\draw[flowline] (5.05,1.3)--(6.19,1.3);
\node[anchor=south,fill=white,inner sep=.5pt] at (5.72,1.45) {$a_0,a_1$};
\draw[trace] (6.20,.67)--(6.20,1.94);
\foreach \y/\m/\col/\str/\sym in {1.94/F/sea/{Full view}/F,.67/L/azure/{Adapter view}/L}{
 \draw[flowline,draw=\col] (6.2,\y)--(6.56,\y);
 \node[anchor=west,text=\col,subhd] at (6.70,\y) {\str\ $\m$};
 \draw[flowline,draw=\col] (9.17,\y)--(9.55,\y);
 \node[anchor=west,text=\col] at (9.69,\y) {$s_{\sym}$};
 \draw[trace] (10.14,\y)--(10.65,\y)--(10.65,1.30);}
\node[note,anchor=west] at (6.70,1.30) {Check both orders};
\fill[ink] (10.65,1.30) circle (.041);
\draw[flowline] (10.65,1.30)--(11.97,1.30);
\node[anchor=west] at (12.13,2.12) {Both views favor $a_1$};
\node[anchor=west] at (12.13,1.61) {and mean support $\geq\eta$};
\draw[ruleline] (12.13,1.20)--(16.27,1.20);
\node[anchor=west,text=sea,subhd] at (12.13,.80) {Yes};
\node[anchor=west,text=sea,subhd] at (13.01,.80) {Adopt $a_1$};
\node[anchor=west,subhd] at (12.13,.31) {No};
\node[anchor=west,subhd] at (13.01,.31) {Keep $a_0$};
\end{tikzpicture}
\caption{\textbf{Training-free verification.} When a decoder proposes two distinct candidates, two views of the same weights score the alternative $a_1$ in both orders. Only the full view uses the world model. Equation~\eqref{eq:verify} combines the two order-averaged scores.}
\label{fig:transfer}
\end{figure}

We freeze the weights $\theta^\star$ after \CC{} training on FuGIBench. Each decoder proposes a decision $a_0$ and, when available, an alternative $a_1$. Two views of the same prefix check the pair (Figure~\ref{fig:transfer}).

Both views use the native video encoder and language adapters. The full branch $F$ also uses the bridge, history and three separate forecast paths. The adapter branch $L$ bypasses these modules.

\paragraph{Task-specific decisions.}
\begin{itemize}
\item \textbf{OVO-Bench.} At a given query time, we combine option probabilities or check a count or binary answer.
\item \textbf{StreamingBench.} On proactive questions $L$ proposes when to speak and $F$ answers. A weak trigger prompts a choice between responding and waiting.
\item \textbf{ProactiveVideoQA.} Each time $L$ triggers, $F$ generates a reply. We check visual details and compare the reply with a second answer from $L$.
\end{itemize}

\paragraph{Dual verification.}
When the candidates differ, each branch $m\in\{F,L\}$ scores $a_1$ in both orders. Let $s_m$ be its mean probability of choosing $a_1$. We replace $a_0$ only when
\begin{equation}\label{eq:verify}
 \min(s_F,s_L)>\tfrac12
 \quad\text{and}\quad (s_F+s_L)/2\geq\eta .
\end{equation}
For $\eta=0.70$, scores of $0.92$ and $0.48$ reach the mean threshold but leave $a_0$ in place because the second branch prefers it. Appendix~\ref{app:verify} lists the candidate pairs.

\section{Experiments}\label{sec:experiments}
\subsection{Setup}
\paragraph{Data and metrics.}
FuGIBench \citep{fugi} tests ten tools in 1,000 synthetic episodes. The 600 handovers test preparation, while 200 long waits and 200 cancellations test restraint. The videos contain 19,109 decisions at one-second intervals. Overall is 100 times the mean reward across episodes. We report $R$, $P$ and $S$ on a 100-point scale and average $P$ over handovers only.

For transfer, we evaluate OVO-Bench \citep{ovo}, StreamingBench \citep{streaming} and ProactiveVideoQA \citep{pvqa}. We compare with five general multimodal models, ten streaming systems and EviBridge \citep{evibridge}. Appendix~\ref{app:systems} lists the models and score sources.

\paragraph{Training and evaluation.}
We adapt an 8B video model with a visual bridge and low-rank adapters \citep{lora}. We first learn from observed evidence and then incorporate predictions from a frozen future predictor. Each path count has its own starting checkpoint, the \emph{parent}. Within each comparison, the four credit rules start independently from that parent and use it as the KL reference. Each updates only the forecast reader for 45 steps with four draws per turn. On FuGIBench we decode greedily and retry invalid outputs once (Appendix~\ref{app:training}). We compute differences before rounding to two decimals.

\subsection{Results on FuGIBench}\label{sec:training-results}
With separate paths, \CC{} raises Overall from 77.10 to 77.95 (Table~\ref{tab:main}). The assistant stays ready 0.42 seconds longer per handover under the ten-second cap, at a cost of 2.62 silence points. In a comparison of complete systems, our pooled model scores 78.18, 13.70 points above the published E-RecentHist result of EviBridge \citep{evibridge}. To isolate the effect of the credit rule, we hold the parent checkpoint, policy sampling budget and readout fixed within each column of Table~\ref{tab:creditrules}.

\subsection{From world model predictions to decisions}\label{sec:readout}
\paragraph{Past observations and future predictions.}
With nine slots and matched budgets, visual forecasts beat past observations by \textbf{1.02} points (77.50 vs.\ 76.48). Both readers omit explicit state inputs. Adding predicted states gives the 77.10 parent (Appendix~\ref{app:interaction}).

\begin{table}[t]
\centering\small
\caption{\textbf{Forecast paths and credit assignment.} FuGIBench Overall. Within each column, the four continuations share a parent. The one-path reader repeats predictions to fill nine slots. The two three-path readouts share weights within each row.}
\label{tab:creditrules}
\begin{tabular*}{\columnwidth}{@{\extracolsep{\fill}}lrrr@{}}
\toprule
& One path & \multicolumn{2}{c}{Three paths ($K=3$)}\\\cmidrule(lr){3-4}
Training & $K=1$ & Separate & MeanRead\\\midrule
Parent &77.23&77.10&77.29\\
\TW{} &77.78&77.66&77.64\\
Diagonal &77.94&77.87&77.97\\
Solo &\textbf{78.06}&77.91&78.04\\
\CC{} &77.90&\textbf{77.95}&\textbf{78.18}\\\bottomrule
\end{tabular*}
\end{table}

\begin{table}[t]
\caption{\textbf{Look Back and Look Ahead at fixed weights.} Each ablation disables one module of the pooled \CC{} reader. Gain is the change in FuGIBench Overall from restoring that module. Appendix~\ref{app:interaction} gives all six history and readout combinations.}
\label{tab:backahead}
\centering\small
\begin{tabular*}{\columnwidth}{@{\extracolsep{\fill}}ccrr@{}}
\toprule
Look Back & Look Ahead & Overall & Gain\\\midrule
Off & On  &77.86& $+0.31$\\
On  & Off &76.68& $+1.49$\\\midrule
On  & On  &\textbf{78.18}& Reference\\\bottomrule
\end{tabular*}
\end{table}

\paragraph{One path versus three.}
Equation~\eqref{eq:pathcov} shows how several paths can link early preparation to a later handover. In all six paired fits the three-path world model achieves a lower validation negative log likelihood than the one-path model. The mixture uses 2.89 effective paths. Predicted states separate most between one and two seconds ahead (Figure~\ref{fig:horizons}).

The decision gain depends on training and readout. One path leads three separate paths by 0.13 points at the parent and after \TW{}. With \CC{}, three paths gain 0.05 points over one. MeanRead adds 0.22 at fixed three-path weights, bringing the total gain to 0.27 (Table~\ref{tab:creditrules}).

\paragraph{Two contributions to the same decision.}
Restoring history attention adds \textbf{0.31} points when the reader pools forecasts. Restoring the forecast update with history enabled adds \textbf{1.49} points (Table~\ref{tab:backahead}). These comparisons hold the other module on, so the gains need not add. Pooling also changes how useful history is. Its contribution rises by 0.33 points when we switch from separate paths to MeanRead at fixed weights (Appendix~\ref{app:interaction}). Replacing the local queries in Eq.~\eqref{eq:attention} by their mean costs 0.21 points. Querying before the history update in Eq.~\eqref{eq:history} while retaining its residual costs 0.03 points.

\paragraph{Forecast content.}
The 1.49-point gain measures the entire update in Eq.~\eqref{eq:cap}. To isolate its content, we keep the reader active and change its inputs. Aligned forecasts gain 0.32 points over cross-video shuffling and 0.30 over elapsed-time averages. Constant slots retain video-dependent queries and gates and score 78.13, close to 78.18 with aligned forecasts. The reader can thus exploit local history even when its forecast inputs are fixed (Appendix~\ref{app:interaction}).

\subsection{From pairing variance to trained decisions}\label{sec:replay}
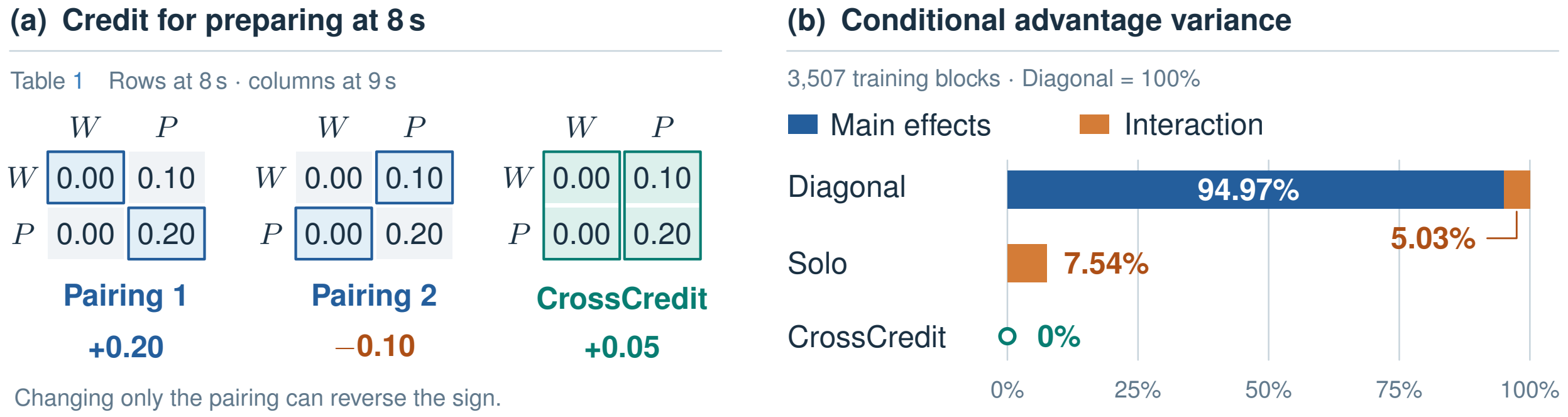
\begin{figure}[t]
\centering
\begin{tikzpicture}[paper,
 selected/.style={draw=azure,line width=.8pt,fill=mist},
 stable/.style={draw=sea,line width=.8pt,fill=foam}]
\node[hd] at (0,4.03) {(a)\enspace Credit for preparing at 8\,s};
\node[hd] at (8.18,4.03) {(b)\enspace Conditional advantage variance};
\draw[ruleline] (0,3.73)--(7.49,3.73) (8.18,3.73)--(16.30,3.73);
\node[note,anchor=west] at (0,3.42) {Table~\ref{tab:two}\quad Rows at 8\,s $\cdot$ columns at 9\,s};
\node[note,anchor=west] at (8.18,3.42) {3,507 training blocks $\cdot$ Diagonal = 100\%};
\foreach \x/\kind in {0.04/1,2.65/2,5.26/3}{
 \begin{scope}[shift={(\x,0)}]
 \node at (.76,2.93) {$W$};
 \node at (1.61,2.93) {$P$};
 \node at (.10,2.40) {$W$};
 \node at (.10,1.81) {$P$};
 \foreach \a/\b/\v/\pick in {.76/2.40/0.00/1,1.61/2.40/0.10/2,.76/1.81/0.00/2,1.61/1.81/0.20/1}{
  \fill[ashbar!27] (\a-.40,\b-.27) rectangle ++(.8,.54);
  \ifnum\pick=\kind
    \draw[selected] (\a-.40,\b-.27) rectangle ++(.8,.54);
  \fi
  \ifnum\kind=3
    \fill[foam] (\a-.40,\b-.27) rectangle ++(.8,.54);
  \fi
  \node at (\a,\b) {\v};}
 \ifnum\kind=3
   \foreach \a in {.76,1.61}{\draw[sea,line width=.78pt] (\a-.40,1.54) rectangle ++(.80,1.13);}
   \node[subhd,text=sea] at (1.185,1.13) {CrossCredit};
   \node[font=\sffamily\bfseries\small,text=sea] at (1.185,.62) {+0.05};
 \else
   \node[subhd,text=azure] at (1.185,1.13) {Pairing \kind};
   \ifnum\kind=1
     \node[font=\sffamily\bfseries\small,text=azure] at (1.185,.62) {+0.20};
   \else
     \node[font=\sffamily\bfseries\small,text=ochre] at (1.185,.62) {$-$0.10};
   \fi
 \fi
 \end{scope}}
\node[note,anchor=west] at (.04,.06) {Changing only the pairing can reverse the sign.};
\fill[azure] (8.19,2.86) rectangle ++(.31,.20);
\node[anchor=west] at (8.63,2.96) {Main effects};
\fill[coral] (11.26,2.86) rectangle ++(.31,.20);
\node[anchor=west] at (11.72,2.96) {Interaction};
\foreach \t in {0,25,50,75,100}{
 \draw[ruleline] (10.50+.055*\t,.48)--++(0,2.1);
 \node[note] at (10.50+.055*\t,.17) {\t\%};}
\foreach \y/\algo in {2.27/Diagonal,1.50/Solo,.73/CrossCredit}{
 \node[anchor=west] at (8.18,\y) {\algo};}
\fill[azure] (10.50,2.07) rectangle ++(5.5*.9497102,.40);
\fill[coral] (10.50+5.5*.9497102,2.07) rectangle (16,2.47);
\node[subhd,text=white] at (13.04,2.27) {94.97\%};
\draw[ochre,line width=.54pt] (15.86,2.04)--(15.86,1.76)--(15.55,1.76);
\node[anchor=east,text=ochre,subhd] at (15.44,1.76) {5.03\%};
\fill[coral] (10.50,1.30) rectangle ++(5.5*.0754347,.40);
\node[anchor=west,text=ochre,subhd] at (11.09,1.50) {7.54\%};
\filldraw[draw=sea,fill=white,line width=1.05pt] (10.50,.73) circle (.078);
\node[anchor=west,text=sea,subhd] at (10.81,.73) {0\%};
\end{tikzpicture}
\caption{\textbf{What crossing removes.} (a) The blue cells mark two Diagonal matchings using only the preparation score. Comparing prepare ($P$) with wait ($W$) within each column and averaging gives the mean of the two credits (Proposition~\ref{prop:rb}). (b) We sum Eq.~\eqref{eq:pairV} across blocks and divide by the Diagonal total. Solo cancels main effects but amplifies the interaction term. \CC{} removes both sources of pairing variance (Proposition~\ref{prop:parts}).}
\label{fig:pairing}
\end{figure}
\begin{figure}[t]
\centering
\begin{tikzpicture}[paper]
\node[hd] at (0,3.87) {(a)\enspace Public benchmarks};
\node[hd] at (8.79,3.87) {(b)\enspace Three-benchmark mean};
\draw[ruleline] (0,3.57)--(8.10,3.57) (8.79,3.57)--(16.3,3.57);
\node[anchor=west,note] at (0,3.22) {Score (points)};
\fill[slatebar] (3.69,3.14) rectangle ++(.25,.16);
\node[anchor=west] at (4.07,3.22) {ALIVE};
\fill[sea] (5.57,3.14) rectangle ++(.25,.16);
\node[anchor=west] at (5.94,3.22) {Ours};
\foreach \v in {0,30,60}{
 \draw[ruleline] (.54,.53+.0217*\v)--(8.10,.53+.0217*\v);
 \node[note,anchor=east] at (.42,.53+.0217*\v) {\v};}
\foreach \x/\lab/\base/\ours/\gain in {1.70/OVO-Bench/68.90/71.31/2.41,4.24/StreamingBench/76.00/76.65/0.65,6.84/ProactiveVideoQA/51.60/52.27/0.67}{
 \fill[slatebar] (\x-.88,.53) rectangle ++(.76,.0217*\base);
 \fill[sea] (\x+.12,.53) rectangle ++(.76,.0217*\ours);
 \node[font=\sffamily\scriptsize,fill=white,inner sep=.4pt] at (\x-.50,.72+.0217*\base) {\base};
 \node[font=\sffamily\bfseries\scriptsize,text=sea,fill=white,inner sep=.4pt] at (\x+.50,.72+.0217*\ours) {\ours};
 \node[subhd,text=sea,fill=white,inner sep=.4pt] at (\x,1.09+.0217*\ours) {+\gain};
 \node at (\x,.19) {\lab};}
\node[anchor=west,note] at (8.79,3.22) {Six highest means};
\node[anchor=east,text=sea,subhd] at (16.3,3.22) {+1.24 vs.\ ALIVE};
\foreach \v in {0,20,40,60}{
 \draw[ruleline] (10.92+.059*\v,.40)--(10.92+.059*\v,2.98);
 \node[note] at (10.92+.059*\v,.17) {\v};}
\foreach \y/\lab/\score/\col in {2.77/Ours/66.74/sea,2.34/ALIVE/65.50/slatebar,1.91/AURA/56.80/ashbar,1.48/VideoChat3/55.03/ashbar,1.05/Qwen3-VL-8B/54.67/ashbar,.62/MOSS-Video/54.47/ashbar}{
 \node[anchor=west] at (8.79,\y) {\lab};
 \fill[\col] (10.92,\y-.113) rectangle ++(.059*\score,.226);
 \node[anchor=east] at (16.23,\y) {\score};}
\end{tikzpicture}
\caption{\textbf{One frozen checkpoint across three public tasks.} (a) Gains over ALIVE's published scores \citep{alive} in points. (b) Each task receives equal weight. Decoders and inference budgets vary. Figure~\ref{fig:panels} compares all systems.}
\label{fig:publicbars}
\end{figure}
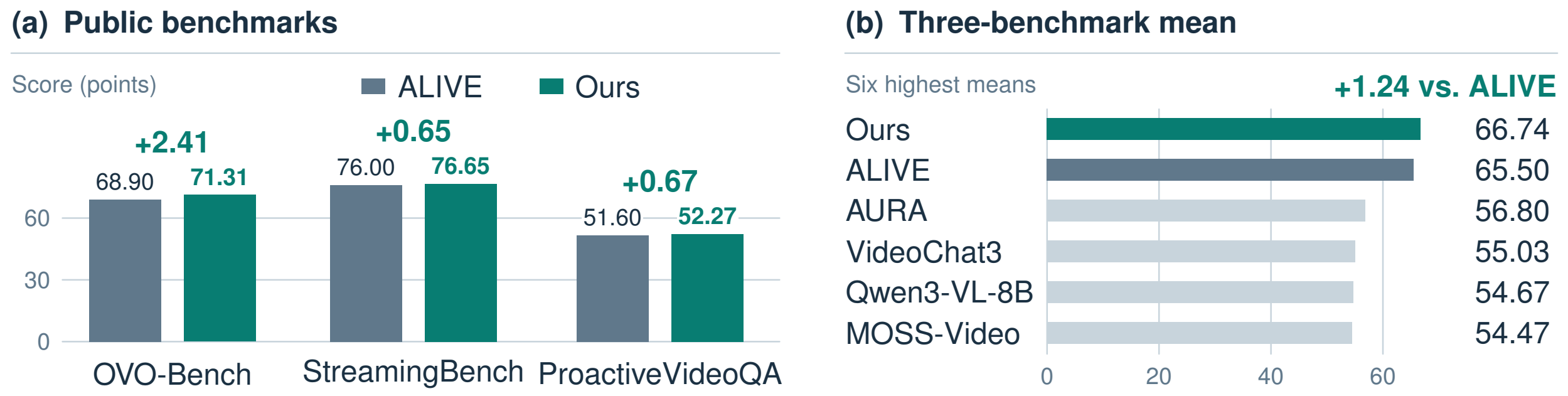

\paragraph{Testing Proposition~\ref{prop:rb}.}
For each of 3,507 stored blocks, averaging over all 24 matchings recovers the \CC{} advantages within $10^{-9}$. Changing the matching alters credit in 2,001 blocks (57.06\%, Figure~\ref{fig:pairing}a). Among comparisons with nonzero \CC{} credit, 6.09\% reverse its sign. As in Table~\ref{tab:two}, a different pairing can turn encouragement into a penalty. Individual changes may cancel in the update. In a separate replay of 73 blocks, changing the matching also changes the reader gradient in 41.

\paragraph{Testing Proposition~\ref{prop:parts}.}
Only 232 matrices have measurable interactions, yet credit varies in 2,001. For Diagonal, the decomposition in Eq.~\eqref{eq:closed} (Figure~\ref{fig:pairing}b) attributes 94.97\% of the summed conditional advantage variance to individual action effects and 5.03\% to interactions. At $n=4$, Solo removes the main effects but raises the interaction coefficient from $2/27$ to $1/9$, retaining 7.54\% of the variance. \CC{} eliminates variation across matchings. Total gradient variance also depends on the sampled responses and outside actions (Appendix~\ref{app:matrix}).

\paragraph{Trained decisions.}
Pairing can change \TW{} credit even with fixed responses (Corollary~\ref{cor:tw}). With three forecast paths and equal policy sampling budgets, \CC{} leads \TW{} by \textbf{0.29} points with separate paths (77.95 vs.\ 77.66) and \textbf{0.54} points with MeanRead (78.18 vs.\ 77.64). It also scores above Diagonal and Solo under both readouts (Table~\ref{tab:creditrules}). With one path, Solo leads with 78.06.

\paragraph{Interpreting the gains.}
Crossing changes how we train the reader. Pooling changes what it reads at inference. Switching to MeanRead at fixed weights adds 0.22 points after \CC{} and costs 0.02 after \TW{}. This explains why pooling widens the gap between the same two trained readers.

\subsection{One checkpoint across three benchmarks}\label{sec:public}
\begin{table}[t]
\caption{\textbf{One frozen checkpoint across three benchmarks.} OVO and Stream report overall scores and PVQA reports mean PAUC ($\omega=0.5$), all out of 100. We selected decoding rules on public benchmark data. Inference budgets vary, and our PVQA judge (Kimi K2.6) may differ from ALIVE's. Bold marks column maxima.}
\label{tab:public}
\centering\small\setlength{\tabcolsep}{2.7pt}
\begin{tabular*}{\columnwidth}{@{\extracolsep{\fill}}lrrr@{\hspace{4pt}}}
\toprule
System & OVO & Stream & PVQA\\\midrule
Qwen3-VL-8B & 54.20\rlap{\textsuperscript{a}} & 66.80\rlap{\textsuperscript{a}} & 43.00\rlap{\textsuperscript{a}}\\
Qwen2.5-Omni-7B & 57.30 & 67.85 & 27.75\\
LLaVA-OneVision-2-8B & 55.71 & 66.11 & 29.53\\
Gemma-3n-E4B-it & 55.90 & 62.31 & 36.04\\
MiniCPM-o-2.6 & 58.59 & 66.13 & 26.58\\\midrule
VideoLLM-Online & 22.79\rlap{\textsuperscript{b}} & 32.50\rlap{\textsuperscript{a}} & 23.60\rlap{\textsuperscript{a}}\\
Flash-VStream & 33.60\rlap{\textsuperscript{a}} & 24.00\rlap{\textsuperscript{a}} & 33.59\\
Dispider & 41.80\rlap{\textsuperscript{a}} & 53.10\rlap{\textsuperscript{a}} & 33.81\\
LiveCC-7B-Instruct & 56.28 & 63.89 & 31.20\\
MMDuet2 & 53.10 & 64.69 & 39.80\\
VideoChat3 & 58.80\rlap{\textsuperscript{a}} & 68.70\rlap{\textsuperscript{a}} & 37.60\rlap{\textsuperscript{a}}\\
MOSS-Video & 68.02 & 59.62 & 35.77\\
JoyAI-VL-Interaction & 60.60\rlap{\textsuperscript{a}} & 67.40\rlap{\textsuperscript{a}} & 28.80\rlap{\textsuperscript{a}}\\
AURA & 65.30\rlap{\textsuperscript{a}} & 73.10\rlap{\textsuperscript{a}} & 32.00\rlap{\textsuperscript{a}}\\
ALIVE & 68.90\rlap{\textsuperscript{a}} & 76.00\rlap{\textsuperscript{a}} & 51.60\rlap{\textsuperscript{a}}\\\midrule
EviBridge &40.21&54.88&28.07\\
\midrule
\textbf{Ours (8B)} &\textbf{71.31}&\textbf{76.65}&\textbf{52.27}\\\bottomrule
\end{tabular*}
\par\smallskip\noindent{\footnotesize\textsuperscript{a}\,Reported in Table~2 of \citet{alive}.\qquad\textsuperscript{b}\,Reported in Table~3 of \citet{past}.}
\end{table}

A single frozen \CC{} checkpoint achieves the highest score in each column of Table~\ref{tab:public}. Its mean of \textbf{66.74} exceeds ALIVE's published 65.50 \citep{alive} by \textbf{1.24} points (Figure~\ref{fig:publicbars}). We evaluated EviBridge's E-RecentHist locally with its native decoder. We selected our decoders at fixed weights. For example, we chose probability averaging after comparing 16 rules on saved OVO-Bench outputs (Appendix~\ref{app:choice}).

The full branch $F$ reads visual history and three separate forecast paths. The adapter branch $L$ bypasses the reader. On the 250 proactive StreamingBench questions, direct decoding produces 45 responses that are both correct and on time. This count rises to 165 when $L$ selects the response time and $F$ supplies the answer, then to 167 after the two branches check weak triggers (Table~\ref{tab:routes}). On ProactiveVideoQA, the branches can revise the text while keeping the timestamp fixed. Reviewing a candidate pair takes up to four additional branch evaluations (Appendix~\ref{app:verify}).

\section{Conclusion}
Our latent world model predicts paths linking early visual cues to later interaction states. The reader queries these paths from local history, and \CC{} estimates the value of preparing early by holding the next action fixed in each comparison. The assistant stays ready longer at a cost in silence. One frozen checkpoint transfers to three public tasks. A next step is to model how people react to the assistant's actions.

\section*{Acknowledgments}
This work was supported by National Natural Science Foundation of China (grant no.~12671341, grant no.~12292980 and grant no.~12292983). The research of Cheng Zhang was supported in part by National Engineering Laboratory for Big Data Analysis and Applications, the Key Laboratory of Mathematics and Its Applications (LMAM) and the Key Laboratory of Mathematical Economics and Quantitative Finance (LMEQF) of Peking University.

Zhichao Huang was supported by the Young Elite Scientists Sponsorship Program by BAST.

\section*{LLM Usage Statement}
We used Codex to help write parts of the code and polish parts of the manuscript.

\begingroup
\small
\setlength{\bibsep}{3pt plus 1pt minus 1pt}
\bibliographystyle{plainnat}
\bibliography{main}
\endgroup
\clearpage
\appendix
\section{Evaluation contract and worked examples}\label{app:protocol}
\paragraph{From events to durations.}
Let $0\le t_1<\dots<t_T<L$ be update opportunities in an episode ending at $L$. A submitted decision contains a state and, when active, a tool identity from the benchmark vocabulary. Expand each decision into a half-open interval ending at the next update or $L$. A declared no-update extends the previous interval, including its tool. The initial waiting state covers any prefix before the first decision. Clip all durations to the reference stream. A delayed decision cannot relabel time preceding its timestamp. The one-second evaluation schedule includes one protocol entry per video that does not require a generated answer. This accounts for the distinction between 20,109 entries and 19,109 decisions. Retry rates use the latter denominator.

\paragraph{Recognition.}
Write $c$ and $\hat c$ for the reference class and the class inferred by the benchmark from the submitted trajectory. On a target let $[\tau,\rho)$ be the reference response interval, $z$ the requested tool, $\hat z$ the tool at the earliest active observation strictly before $\tau$, and $\widehat{\mathcal R}$ the union of all held response intervals. Then
\begin{equation}
 R=\begin{cases}
 \one\{\hat c=c,\ \hat z=z\}\,\dfrac{|\widehat{\mathcal R}\cap[\tau,\rho)|}{|\widehat{\mathcal R}\cup[\tau,\rho)|}, &c=\text{target},\\[5pt]
 \one\{\hat c=c\}, & c\in\{\text{ordinary},\text{cancelled}\}.
 \end{cases}
\end{equation}
A missing tool fails the target identity check. A change of tool near the response cannot retroactively repair an earlier wrong identity. If a response of duration $D$ starts $e$ seconds too early but ends on time, its alignment is $D/(D+e)$. If it starts $e$ seconds late and ends on time, alignment is $\max(0,1-e/D)$. The two errors with equal absolute timing discrepancy can therefore receive different scores.

\paragraph{Preparation and silence.}
Let $\widehat{\mathcal P}$ denote held preparation times, $\widehat{\mathcal A}$ the union of preparation and response times, and $\mathcal W$ reference waiting times. With $|\cdot|$ denoting duration, the benchmark uses
\begin{equation}
 d=\sup\{u\in[0,\tau]:[\tau-u,\tau)\subseteq\widehat{\mathcal P}\},\qquad
 P=\min(1,d/10),\qquad S=1-\frac{|\mathcal W\cap\widehat{\mathcal A}|}{|\mathcal W|}.
\end{equation}
Set $S=1$ for empty $\mathcal W$. The preparation score measures state continuity and is independent of tool correctness. A run may extend into the reference waiting interval and thereby lower $S$. Compute $H(P,S)$ within each target before pooling the 600 target and 400 non-target scores. Some evaluation summaries call $S$ safety. We use the benchmark term silence throughout to avoid implying a physical safety guarantee.

\paragraph{Numerical check.}
Suppose the reference is waiting on $[0,6)$, preparation on $[6,10)$ and response on $[10,12)$. A correct policy that waits until 6, prepares for four seconds and responds exactly has $R=S=1$, $P=0.4$ and $\Rwd=11/14$. Starting preparation at 4 instead gives $P=0.6$ and $S=2/3$, hence $\Rwd=31/38$. The metric favors the second policy in this example despite two seconds of unnecessary activity. Moving the preparation onset all the way to 0 would set $S=0$ and reduce $\Rwd$ to $1/2$. This example motivates reporting all three components even when the aggregate rises.

\paragraph{Output validity.}
We distinguish benchmark scoring from the public and stricter submission checks. The second pass is conditional on a malformed first answer. It uses the same evidence cutoff, does not query a later frame and leaves valid answers untouched. The final emitted action enters the trajectory. A fallback action may alter its duration and the class assigned to the episode. A numerical score alone is consequently insufficient to establish a valid run.

\section{Observed evidence and the forecast interface}\label{app:arch}
\paragraph{Two paths from one prefix.}
An evidence item consists of a 1,024-dimensional feature $x_r$, interval $[l_r,f_r]$, spatial index and type. A cutoff check rejects any interval with $f_r>t$ up to floating-point tolerance. The history bridge operates on the available evidence tokens. In parallel, the forecasting module encodes the original feature set. The reader uses the history bridge output for its queries. Thus disabling generated text history leaves both sources of visual evidence available. The following description concerns the evidence interface, independent of the backbone hidden size.

\begin{table}[htbp]
\centering\small
\caption{\textbf{Shapes and transformations for one cutoff.} $N$ is the number of evidence items, $D$ is the language embedding width, $K$ is the number of components and $H=3$ is the number of horizons. There is no need to append forecast tokens to the language sequence.}
\label{tab:shapes}
\begin{tabular*}{.98\textwidth}{@{\extracolsep{\fill}}lll@{}}
\toprule
Quantity & Shape & Construction\\\midrule
Evidence & $N\times1024$ & Prefix features with interval metadata\\
Predictor memory & $N\times256$ & Two pre-normalized encoder layers, four heads\\
Forecast queries & $KH\times256$ & Learned component and continuous horizon code\\
Latent forecasts & $K\times H\times1024$ & Standardized prefix mean plus predicted residual\\
State probabilities & $K\times H\times3$ & Softmax over waiting, preparation and response\\
Mixture weights & $K$ & Linear map of average memory followed by softmax\\
Observed representation & $N\times D$ & Bridge and observed-history residual\\
Reader attention & $N\times KH$ & Width 64, with a log mixture prior per slot\\
Returned representation & $N\times D$ & History-aware token plus gated, clipped update\\\bottomrule
\end{tabular*}
\end{table}

\paragraph{Encoding time.}
The predictor applies a layer normalization, linear projection and GELU to $x_r$. For each interval it separately embeds the elementwise $\log(1+u)$ transform of $u=(t-l_r,t-f_r,f_r-l_r,t)$ after clamping below at zero. The sum of feature, time, spatial and type embeddings enters the encoder. Its feed-forward width is 512 with zero dropout. A query for $(k,h)$ adds a component vector to an MLP of $\log(1+h)$. Four-head cross-attention retrieves information from the memory. A residual MLP precedes the feature and state heads. This is direct multi-horizon prediction, so the estimate at four seconds need not consume the estimate at one second.

\paragraph{From predictions to slots.}
The reader restores the training-set feature mean $m_z$ and scale $s_z$ before projection. With $\phi$ denoting GELU and $L_i$ affine maps,
\[
 F_{\rm vis}(\mu)=L_2\big(\phi(L_1(\mathrm{LN}(s_z\odot\mu+m_z)))\big),\qquad
 e_{kh}=E_{\rm path}[k]+L_4(\phi(L_3(\log(1+h))))+v_{\rm pred}.
\]
The code combines a learned path lookup, a continuous time embedding and a shared type vector. For $\widehat b_r=\mathrm{LN}(b_r)$ and $\widehat u_{kh}=\mathrm{LN}(u_{kh})$, the projections and gate are
\[
 q_r=W_Q\widehat b_r,\quad
 \kappa_{kh}=W_K\widehat u_{kh},\quad v_{kh}=W_V\widehat u_{kh},\quad
 g_r=\operatorname{sigmoid}(w_g^\top\widehat b_r+c_g).
\]
The history gate uses an affine map of $\mathrm{LN}(b_r^0)$ followed by a sigmoid.

\paragraph{Initialization and routing.}
The reader copies the visual projector and the history attention normalization, query, key, value and gate parameters into a separate module. The visual projector applies layer normalization to the restored feature, then maps $1024\to1024\to D$ with GELU between the affine layers. The state projection has no bias. The forecast time embedding has hidden width 64. We initialize the forecast-type vector and the new output projection to zero. This gives a zero residual at initialization for any gate value. The observed path uses $\eta_b=0.05$. We set $\lambda=0.05$ in Eq.~\eqref{eq:cap}. The cap uses the detached norm of the observed token with $\epsilon=10^{-8}$. In particular, for a zero observed vector the module cannot create a nonzero replacement. The bound applies independently to each token and does not imply a Lipschitz bound for autoregressive decoding.

\paragraph{Holding the reader width fixed.}
The 8B history control fills the nine reader slots with past evidence. It uses evenly spaced observed features, zero state inputs and the age of each observation. The corresponding visual forecast control keeps the predicted visual features, mixture weights and future horizons but zeros the state vector before its linear map in both training and evaluation. The one-path predictor is trained separately with the same three horizons. We repeat its three predictions three times before adding the reader's position embeddings. This keeps the reader size fixed and gives it three distinct forecasts. The three-path predictor supplies nine forecasts. The one-path control tests what a predictor trained with one component can learn. Selecting the most probable of three fitted paths tests a different question about inference (Appendix~\ref{app:controls}).

\paragraph{Constant and time-only forecasts.}
Let $Z(X_{\le t})$ collect the raw visual predictions, state probabilities and path weights, before pooling. Let $\mathcal D_{\rm train}$ be the set of indexed training prefixes for the frozen predictor. For each $a\in\mathcal D_{\rm train}$, denote the output by $Z_a$ and the elapsed cutoff by $t_a$. Let $\mathcal I_s=\{a:t_a=s\}$, and let $s(t)$ be the largest training cutoff at or below $t$, using the minimum cutoff if $t$ precedes them all. We substitute
\[
 Z_{\rm const}=\frac{1}{|\mathcal D_{\rm train}|}\sum_{a\in\mathcal D_{\rm train}} Z_a,\qquad
 Z_{\rm time}(t)=\frac{1}{|\mathcal I_{s(t)}|}\sum_{a\in\mathcal I_{s(t)}}Z_a .
\]
We average each component separately, keeping path and horizon indices aligned. Equation~\eqref{eq:meanread} then pools the resulting features and probabilities using the resulting path weights. Neither control needs the event time or video duration.

\paragraph{Path probabilities and local evidence.}
Let $\nu(k,h)=\pi_k/3$ be the distribution over the three horizons of each path before observing the query. For observed region $r$, put $s_{rkh}=q_r^\top\kappa_{kh}/\sqrt{d_q}$. Equation~\eqref{eq:attention} chooses a distribution over the $3K$ slots that balances relevance to the region against deviation from the path probabilities,
\[
 \alpha_r=\arg\max_{w\in\Delta_{3K}}
 \left\{\sum_{k,h}w_{kh}s_{rkh}-D_{\rm KL}(w\Vert\nu)\right\}.
\]
Here $\Delta_{3K}$ contains the nonnegative weights summing to one. For $Z_r=\sum_{k,h}\nu(k,h)\exp(s_{rkh})$, substituting $\alpha_{rkh}=\nu(k,h)\exp(s_{rkh})/Z_r$ rewrites the objective as $\log Z_r-D_{\rm KL}(w\Vert\alpha_r)$. It attains its maximum at $w=\alpha_r$. This identity explains the log prior in the attention computation. Both terms depend only on observed data. No future target enters the query.

\paragraph{Changing the query.}
Write $b_r^0$ for the projected token before history attention and $Q$ for normalization followed by query projection. The shared query replaces each $q_r$ with $\tfrac1N\sum_s Q(b_s)$. The other control uses $Q(b_r^0)$ at each location. Both retain $b_r$ in Eq.~\eqref{eq:cap}, so a query change is distinct from bypassing history altogether.

\section{Fitting and interpreting the short-horizon mixture}\label{app:forecast}
\paragraph{A path-level mixture.}
At a fixed cutoff $t$, consider all available targets. Conditional on component $k$, we use a product of latent Gaussian densities and state probabilities across horizons. After summing over $k$, different horizons need no longer be independent. In particular, for two categorical events $A$ and $B$ at distinct horizons, write $p_k^A=\Pr(A\mid k,X_{\le t})$ and $p_k^B=\Pr(B\mid k,X_{\le t})$. Expanding the right side of Eq.~\eqref{eq:pathcov} gives
\[
 \sum_k\pi_k p_k^A p_k^B-\left(\sum_k\pi_k p_k^A\right)\left(\sum_k\pi_k p_k^B\right).
\]
Indeed, the product within each path gives $\Pr(A,B\mid X_{\le t},k)=p_k^A p_k^B$. Averaging this product over $k$ gives the first term. Averaging each marginal probability separately gives the product in the second term. Taking a separate mixture at each horizon would force this expression to zero under the product model. Sharing an index permits temporal dependence without enforcing a particular transition order. It does not guarantee that the fitted components actually differ.

\paragraph{Learning several futures from one observed outcome.}
Each prefix has one recorded continuation and no path label. A path that assigns higher likelihood to that continuation receives a larger share of the learning signal relative to its prior weight. With $\pi=\operatorname{softmax}(\eta)$, define the posterior responsibility $\gamma_k$ by Bayes' rule. Differentiating Eq.~\eqref{eq:mix} gives
\begin{equation}\label{eq:pathgrad}
 \gamma_k=\frac{\pi_k\exp \ell_k}{\sum_j\pi_j\exp \ell_j},\quad
 \frac{\partial\mathcal L_{\rm pred}}{\partial\eta_k}=\pi_k-\gamma_k,\quad
 \frac{\partial\mathcal L_{\rm pred}}{\partial\mu_{kh}}=\frac{\gamma_k m_h^z}{\sigma_z^2}(\mu_{kh}-z_h).
\end{equation}
In Eq.~\eqref{eq:pathgrad}, the shared variance determines how strongly a visual residual affects the update. When the observed continuation raises the probability of path $k$, $\gamma_k>\pi_k$ and the loss gradient favors increasing its logit. The factor $\gamma_k$ weights the feature error for the entire path, so evidence at one horizon can change how much the predictor learns at another. The path prior in Eq.~\eqref{eq:attention} uses $\pi_k$. Computing $\gamma_k$ requires the realized future.

Near the end of a video a target may be missing. The masks in Eq.~\eqref{eq:joint} remove its log score and gradient. We use finite placeholders before masking, skip prefixes with no targets and evaluate Eq.~\eqref{eq:mix} by log-sum-exp. Likelihood comparisons use the same feature scaling, variance, horizons and masks.

\paragraph{The meaning of MeanRead.}
Under the fitted mixture, the law of total expectation gives
$\mathbb E[z_h\mid X_{\le t}]=\sum_k\pi_k\mu_{kh}=\bar\mu_h$.
Likewise $\Pr(s_{t+h}=s\mid X_{\le t})=\sum_k\pi_k\rho_{kh}(s)=\bar\rho_h(s)$ for each state $s$. For any point prediction $a$ at this prefix,
\[
 \mathbb E[\|z_h-a\|^2\mid X_{\le t}]
 = \mathbb E[\|z_h-\bar\mu_h\|^2\mid X_{\le t}]
     +\|\bar\mu_h-a\|^2 .
\]
The cross term vanishes because the conditional mean of $z_h-\bar\mu_h$ is zero. Thus the mean minimizes squared feature error under the model. MeanRead applies these two averages before projection and attention (Eq.~\eqref{eq:meanread}). A language model can react differently to the averaged features and to distinct paths, so we test the resulting decisions directly.

\paragraph{Checking whether paths predict different outcomes.} A mixture may give weight to several paths even if their predictions coincide. We therefore measure both path usage and the distances between their predictions.
We evaluate the frozen three-path predictor on 7,108 validation prefixes from 480 views of 240 source videos. At each horizon we compare all three unordered path pairs. For paths $k,l$, the visual distance is $\|\mu^{\rm raw}_{kh}-\mu^{\rm raw}_{lh}\|_2/\sqrt{1024}$, where $\mu^{\rm raw}$ reverses feature standardization before reader projection. The state distance is total variation, $\tfrac12\|\rho_{kh}-\rho_{lh}\|_1$. We average over pairs, then over prefixes within each view, then equally over eligible views.

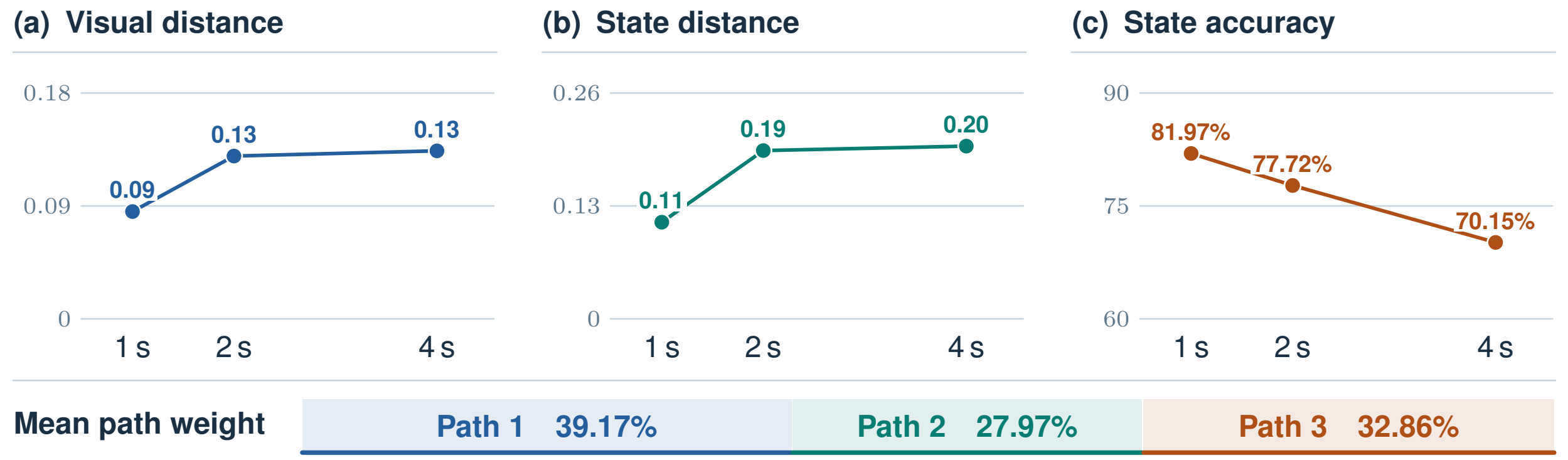
\begin{figure}[htbp]
\centering
\begin{tikzpicture}[paper]
\foreach \dx/\tname/\colorname/\lo/\hi/\a/\b/\c/\la/\lb/\lc in {
0/{(a)\enspace Visual distance}/azure/0/.18/.085518/.129762/.133891/0.09/0.13/0.13,
5.58/{(b)\enspace State distance}/sea/0/.26/.111245/.193736/.198848/0.11/0.19/0.20,
11.16/{(c)\enspace State accuracy}/ochre/60/90/81.9709/77.7159/70.1498/{81.97\%}/{77.72\%}/{70.15\%}}{
\begin{scope}[shift={(\dx,0)}]
 \node[hd] at (0,3.69) {\tname};
 \draw[ruleline] (0,3.40)--(5.10,3.40);
 \foreach \i in {0,.5,1}{
  \draw[ruleline] (.72,.59+2.38*\i)--(5.07,.59+2.38*\i);
  \node[anchor=east,note] at (.62,.59+2.38*\i)
   {\pgfmathparse{\lo+\i*(\hi-\lo)}\pgfmathprintnumber[fixed,precision=2]{\pgfmathresult}};}
 \draw[\colorname,line width=1.08pt] (1.26,{.59+2.38*(\a-\lo)/(\hi-\lo)})--(2.33,{.59+2.38*(\b-\lo)/(\hi-\lo)})--(4.47,{.59+2.38*(\c-\lo)/(\hi-\lo)});
 \foreach \h/\v/\lab in {1/\a/\la,2/\b/\lb,4/\c/\lc}{
  \coordinate (v) at (.19+1.07*\h,{.59+2.38*(\v-\lo)/(\hi-\lo)});
  \filldraw[fill=\colorname,draw=white,line width=.5pt] (v) circle (2.45pt);
  \node[anchor=south,inner sep=.7pt,fill=white,font=\sffamily\bfseries\scriptsize,text=\colorname] at ([yshift=3.1pt]v) {\lab};
  \node at (.19+1.07*\h,.30){\h\,s};}
\end{scope}}
\draw[ruleline] (0,-.06)--(16.26,-.06);
\node[subhd,anchor=west] at (0,-.54) {Mean path weight};
\foreach \x/\v/\k/\n/\col in {3.05/.39167/1/39.17/azure,8.22/.27971/2/27.97/sea,11.92/.32862/3/32.86/ochre}{
 \fill[\col!12] (\x,-.82) rectangle ++(13.17*\v,.56);
 \draw[\col,line width=1.35pt] (\x,-.82)--++(13.17*\v,0);
 \node[text=\col,subhd] at (\x+6.585*\v,-.54) {Path \k\quad \n\%};}
\end{tikzpicture}
\caption{\textbf{Predictions by horizon.} Mean pairwise distances between paths grow fastest from one to two seconds in both (a) visual feature space and (b) state probability space. (c) Accuracy of the most probable state under the mixture falls through four seconds. Each panel has its own vertical scale. Path probabilities are shared across horizons.}
\label{fig:horizons}
\end{figure}

\noindent\textbf{All three paths receive substantial weight and differ in both visual features and state probabilities.}
This rules out identical predictions across all paths. The covariance in Eq.~\eqref{eq:pathcov} also depends on how the differences align across time.
The average path weights are 39.17\%, 27.97\% and 32.86\%. Mean prefix entropy $-\sum_k\pi_k\log\pi_k$ is 1.06 nats (using natural logarithms), giving an effective path count of 2.89 after exponentiation. The components need not have fixed semantic roles. Relabeling them leaves the mixture unchanged.

For state prediction we use $\sum_k\pi_k\rho_{kh}$ and apply the state mask at each horizon. At one, two and four seconds the eligible counts are 6,215, 5,735 and 4,775. Negative log likelihood rises from 0.43 to 0.52 to 0.68 nats. Both the uncertainty of later events and the change in eligible targets can affect this comparison. In all six paired fits, the three-path predictor achieves lower joint negative log-likelihood on the validation set than the single-path predictor.

\section{Adjacent-turn credit and conditional variance}\label{app:credit}
\subsection{Computing the training signal}
For each video, independently sample four responses from each fixed prefix and collect equal-index draws into tracks. Equation~\eqref{eq:loo} subtracts the mean of the other $n-1$ entries. Equivalently, define $C(v)=\tfrac{n}{n-1}(v-\bar v\mathbf{1})$ for any vector of $n$ scores, where $\bar v$ is its arithmetic mean and $\mathbf 1$ is the vector of ones. The following procedure computes the advantage for every sampled response, including endpoints.

\begin{algorithm}[htbp]
\caption{\CC{} for one recorded video}
\label{alg:credit}
\begin{algorithmic}[1]
\REQUIRE Submitted actions $a_t^i$, original token sequences $y_t^i$, scorer $\Rwd$, $n=4$
\STATE Set all advantages to zero. Start an empty cache keyed by complete action-code sequences.
\STATE Draw $s\sim\mathrm{Uniform}\{0,1\}$. If $s=1$, make turn 1 a singleton.
\STATE Pair consecutive remaining turns, assigning the final turn to a singleton if needed.
\STATE Draw one turn $t_{\rm KL}$ uniformly from all turns of the video.
\FOR{each block $B$ in temporal order}
 \STATE Draw $b$ uniformly from $\{1,\ldots,n\}$ and use track $b$ outside $B$.
 \IF{at least one turn in $B$ has more than one distinct action code}
  \IF{$B=\{t,t+1\}$}
   \STATE Compute $M_{ij}$ using Eq.~\eqref{eq:matrix} for every $(i,j)$, looking up repeated paths in the cache.
   \STATE Assign $A_t=C(M\mathbf{1}/n)$ and $A_{t+1}=C(M^\top\mathbf{1}/n)$.
  \ELSE
   \STATE For $B=\{t\}$ compute $v_i=\Rwd(a^b_{<t},a_t^i,a^b_{>t})$ for all $i$ and set $A_t=C(v)$.
  \ENDIF
 \ENDIF
\ENDFOR
\STATE Replay the original sampled tokens for nonzero credit or at $t_{\rm KL}$.
\STATE \textbf{Return} Advantages $A$, sampled KL turn $t_{\rm KL}$ and cached scores
\end{algorithmic}
\end{algorithm}

Each turn belongs to exactly one block. At most $n^2$ full scores per pair and $n$ per singleton are needed beyond evaluating the background tracks. These additional scorer calls reuse the original $n$ policy samples at each turn. If one side has one unique decision and the other has $m$ unique decisions, at most $m$ distinct paths arise. For any pair the diagonal cell $M_{bb}$ must reproduce the score of track $b$. The centered advantages sum to zero within each turn. These invariants allow checks without a second model evaluation. The cache saves scorer calls. It cannot turn the resulting scores into independent samples.

\paragraph{Training loss.}
For response $y_t^i$ let $\ell_{ti}$ be its length and $\mathcal S_{tir}$ the retained token support at position $r$. The tilde identifies the distribution used for replay. For logits $l_v$ at a fixed token history, temperature $T_s>0$ and the retained set $\mathcal S$ (including ties), it is
\[
 \tilde p_\theta(v\mid\mathcal S)=
 \frac{\one\{v\in\mathcal S\}\exp(l_v/T_s)}
 {\sum_{u\in\mathcal S}\exp(l_u/T_s)} .
\]
The response probability in Section~\ref{sec:cross} is the product over its tokens. Let $p_\theta$ and $p_0$ be the untruncated token distributions of the current and frozen parent readers at the same prefix and sampled token history. Suppressing those conditioning variables, the response terms are
\begin{equation}
 L_{ti}=-A_t^i\sum_{r=1}^{\ell_{ti}}\log\tilde p_\theta(y_{tir}\mid\mathcal S_{tir})
 +\frac{\beta\one\{t=t_{\rm KL}\}}{\ell_{ti}}\sum_{r=1}^{\ell_{ti}}D_{\rm KL}(p_\theta\Vert p_0)_{tir}.
\end{equation}
The negative sign implements ascent on reward when we minimize the loss. We treat $A_t^i$ as a constant during replay. Sum the terms over turns and average over sampled tracks and videos. KL sampling estimates a turn average within the video. The first term instead sums credit over turns. The materialized policy samples include the initial malformed response if the final action required a retry. The fallback may be shared across invalid draws at the same prompt. No gradient is taken through the retry or the discrete scorer. We analyze the pairing operation separately from any bias due to these training choices.

\subsection{Proof of Proposition~\ref{prop:rb}}
\paragraph{Average the assignments before the gradient step.}
Let $\sigma$ be a uniform permutation independent of $\mathcal F$. Under this assignment, the vector of scores for the first turn has entries $d_i^\sigma=M_{i,\sigma(i)}$. The corresponding entries for the second turn are $e_j^\sigma=M_{\sigma^{-1}(j),j}$. Define the row and column mean vectors as $\bar M_{\rm row}=M\mathbf 1/n$ and $\bar M_{\rm col}=M^\top\mathbf 1/n$. Each cell in a given row or column occurs in $(n-1)!$ of the $n!$ matchings, so
\[
 \E_\sigma[d^\sigma\mid\mathcal F]=\bar M_{\rm row},\qquad
 \E_\sigma[e^\sigma\mid\mathcal F]=\bar M_{\rm col}.
\]
Write $g_i$ and $h_j$ for the two turns' response log-probability gradients, including any fixed normalization. Define the vector-valued update
\[
 G(d,e)=\sum_i C(d)_i g_i+\sum_j C(e)_j h_j.
\]
The map $C$ is linear and $G$ is linear in the stacked pair $(d,e)$. Consequently the conditional mean of $G(d^\sigma,e^\sigma)$ is $G(\bar M_{\rm row},\bar M_{\rm col})$, proving Eq.~\eqref{eq:pairmean} coordinate by coordinate. With finite second moments, the law of total variance applied in any fixed direction $v$ gives
\begin{equation}
 \operatorname{Var}(v^\top G_\sigma)-\operatorname{Var}(v^\top G_\times)
 =\E\!\left[\operatorname{Var}_\sigma(v^\top G_\sigma\mid\mathcal F)\right].
\end{equation}
Here $G_\sigma$ and $G_\times$ denote the full vectors. Choosing a coordinate vector yields Eq.~\eqref{eq:pairvariance}. Equality holds precisely when that projected update is constant across matchings for almost every sampled pool and background. The proof requires no independence among the cells. It extends to sums over blocks by conditioning on all draws and backgrounds together. A fixed KL term given $\mathcal F$ leaves the identity intact. Clipping or rescaling each matching by its own standard deviation can break linearity. \hfill$\square$

\subsection{Proof of Proposition~\ref{prop:parts} for Diagonal}\label{app:decomp}
Fix any real $n\times n$ reward matrix with $n\ge 2$. All expectations in this subsection condition on $\mathcal F$. The only random variable is one uniform permutation $\sigma$ of the columns, shared by both turns. We keep repeated responses as distinct draws.

\paragraph{Step 1. Separate the two main effects from the interaction.}
Let $\mu=\one^\top M\one/n^2$, $r=M\one/n-\mu\one$ and $c=M^\top\one/n-\mu\one$. Subtracting these means leaves a doubly centered matrix $E$,
\begin{equation}\label{eq:anova}
 M=\mu\one\one^\top+r\one^\top+\one c^\top+E,\qquad
 \one^\top r=\one^\top c=0,\qquad E\one=E^\top\one=0.
\end{equation}
Under $\langle B,D\rangle_F=\sum_{ij}B_{ij}D_{ij}$, the constant part is orthogonal to each centered term. The two main effects have inner product $(\one^\top r)(\one^\top c)=0$. Their inner products with $E$ are $r^\top E\one$ and $\one^\top Ec$, both zero. The four components are therefore mutually orthogonal, giving
\begin{equation}\label{eq:energy}
 \|M-\mu\one\one^\top\|_F^2=n(\|r\|_2^2+\|c\|_2^2)+\|E\|_F^2 .
\end{equation}
The factor $n$ counts the copies of each row or column effect. A common-column comparison cancels $c_j$ exactly. With $\Delta_j=M_{ij}-M_{\ell j}$ for fixed $i,\ell$ and uniform $j$,
\begin{equation}\label{eq:interaction}
 \operatorname{Var}_j(\Delta_j)=\frac1n\sum_j(E_{ij}-E_{\ell j})^2
 =\frac{1}{2n^2}\sum_{j,j'}(\Delta_j-\Delta_{j'})^2.
\end{equation}
The first equality uses the zero row sums. The second follows by expanding the square for two independent columns. All such variances vanish exactly when every row of $E$ is identical, hence zero by its column sums. In Table~\ref{tab:two} the common-column gains are $0$ and $0.10$. Their standard deviation is $0.05$.

\paragraph{Step 2. Express the matching errors in a common order.}
Let $P_\perp=I-\one\one^\top/n$ project off the constant vector. Set $\alpha=n/(n-1)$, so $C(v)=\alpha P_\perp v$. Stack the two turns' advantages in their original draw order,
\[
 A^\times=\alpha(r,c),\qquad A^\sigma=(C(d^\sigma),C(e^\sigma)),\qquad
 V_{\rm diag}(M)=\frac{1}{2n}\E_\sigma\|A^\sigma-A^\times\|_2^2 .
\]
The expectation of $A^\sigma$ is $A^\times$ by the averaging argument above. Thus $V_{\rm diag}(M)$ averages the population variances of the individual advantages. To compute the norm, reorder \emph{both} second-turn vectors by $j=\sigma(i)$. Let $c_\sigma=(c_{\sigma(i)})_i$ and $z_i=E_{i,\sigma(i)}$. In row order the matched scores for both turns are $\mu\one+r+c_\sigma+z$. Subtracting the respective full advantages $\alpha r$ and $\alpha c_\sigma$ gives
\begin{equation}\label{eq:pairerrors}
 \|A^\sigma-A^\times\|_2^2=\alpha^2\big(\|c_\sigma+P_\perp z\|_2^2+\|r+P_\perp z\|_2^2\big).
\end{equation}
The cross terms disappear in expectation. Indeed, $P_\perp r=r$ and $P_\perp c_\sigma=c_\sigma$, so
\[
 \E_\sigma[r^\top P_\perp z]=\tfrac1n\sum_{ij}r_i E_{ij}=0,\qquad
 \E_\sigma[c_\sigma^\top P_\perp z]=\tfrac1n\sum_{ij}c_j E_{ij}=0.
\]
These cancellations use the row and column sums of $E$, respectively. The selected entries of $z$ need not be independent.

\paragraph{Step 3. Account for sampling without replacement.}
Put $D=\|E\|_F^2$. Each cell is selected with probability $1/n$, so $\E_\sigma\|z\|^2=D/n$. Two cells in distinct rows and distinct columns are jointly selected with probability $1/[n(n-1)]$. For fixed $(i,j)$ the sum over the remaining rows and columns is $\sum_{k\ne i,\,l\ne j}E_{kl}=E_{ij}$ by inclusion and exclusion. Counting ordered pairs gives
\begin{align*}
 \E_\sigma(\one^\top z)^2
 &=\frac{D}{n}+\frac{1}{n(n-1)}
   \sum_{i,j} E_{ij}\!\!\sum_{k\ne i,\,l\ne j}\!\!E_{kl}
 =\frac{D}{n-1},\\
 \E_\sigma\|P_\perp z\|^2
 &=\E_\sigma\|z\|^2-\frac1n\E_\sigma(\one^\top z)^2
 =\frac{n-2}{n(n-1)}D.
\end{align*}
Taking expectations in Eq.~\eqref{eq:pairerrors} and dividing by $2n$ now yields
\[
 V_{\rm diag}(M)=\frac{\alpha^2}{2n}\left(\|r\|^2+\|c\|^2+\frac{2(n-2)}{n(n-1)}D\right)
 =\frac{n}{2(n-1)^2}(\|r\|^2+\|c\|^2)+\frac{n-2}{(n-1)^3}D .
\]
This proves the Diagonal formula in Eq.~\eqref{eq:closed}. \hfill$\square$

\paragraph{Checks at two and four draws.}
For $n=2$, a doubly centered matrix has equal diagonal entries and equal off-diagonal entries. Either matching selects a constant interaction vector that centering removes. For $M^P$ in Section~\ref{sec:cross}, the credit for preparing at 8\,s is $0.20$ or $-0.10$. At 9\,s it is $0.20$ or $0.10$. Thus the two variances are $0.15^2$ and $0.05^2$. Their average, $0.0125$, agrees with Eq.~\eqref{eq:closed} for row and column effects of magnitude $0.025$ and $0.075$. For $n=4$ we have $V_{\rm diag}(M)=\tfrac29(\|r\|^2+\|c\|^2)+\tfrac{2}{27}\|E\|_F^2$. Equivalently, each unit of main-effect energy in Eq.~\eqref{eq:energy} contributes $1/18$ to $V_{\rm diag}$, while each unit of interaction energy contributes $2/27$. Appendix~\ref{app:matrix} uses these weights to interpret the training matrices.

\subsection{Proof of Proposition~\ref{prop:parts} for Solo and \CC{}}\label{app:solo}
\paragraph{Link to Diagonal.}
For fixed draw indices, Diagonal takes $\sigma(i)=i$. Its scores are fixed once the ordered draws are fixed. If the draws at each turn are independent and exchangeable, relabeling the second turn by a uniform permutation before pairing preserves the distribution of a two-turn update at a fixed external background. The variation in Eq.~\eqref{eq:closed} describes the effect of this relabeling. It does not require that training explicitly shuffle the indices.

\paragraph{Link to Solo.}
Hold the same outside actions fixed. To represent the first-turn Solo comparison, let $J$ be a uniform column shared by all rows. For the other turn take a uniform row $I$ shared by all columns. The doubly centered interaction in Eq.~\eqref{eq:anova} gives
\[
 A^{\rm solo}_t=C(M_{\cdot J})=\alpha(r+E_{\cdot J}),\qquad
 A^{\rm solo}_{t+1}=C((M_{Ij})_{j=1}^n)=\alpha(c+(E_{Ij})_{j=1}^n),\qquad
 \alpha=\frac{n}{n-1}.
\]
The common column effect cancels at $t$ and the common row effect cancels at $t+1$. Each residual has mean zero over the chosen neighbor, so $\mathbb E[A^{\rm solo}\mid M]=A^\times$ in the stacked notation of Appendix~\ref{app:decomp}. The same identity holds for updates that weight fixed response gradients linearly. Each column is chosen with probability $1/n$, giving $\mathbb E_J\|E_{\cdot J}\|^2=\|E\|_F^2/n$, and the analogous identity holds for rows. Hence
\begin{equation}\label{eq:solo}
 V_{\rm solo}(M)=\frac{1}{2n}\mathbb E\!\left[\|A^{\rm solo}-A^\times\|^2\mid M\right]
 =\frac{\alpha^2}{2n}\frac{2\|E\|_F^2}{n}
 =\frac{\|E\|_F^2}{(n-1)^2}.
\end{equation}
Solo agrees with full pairing on an additive matrix. For the preparation example in Table~\ref{tab:two}, its first-turn comparison is $0$ or $0.10$ with equal probability, while full pairing gives $0.05$. Equation~\eqref{eq:solo} isolates neighbor choice at a common outside background. The trained Solo control draws a background separately for each turn. The full row and column means are invariant to reordering after alignment, so $V_\times=0$. This completes the proof. \hfill$\square$

\paragraph{Scoring cost.}
With $n=4$, Diagonal scores four pairings and \CC{} scores at most sixteen, using the same eight responses. Solo evaluates up to four replacements for each of the two turns. Repeated action sequences can share a cache entry. Once training changes the policies, the sets of sampled actions may diverge.

\subsection{Rematching the TurnWise advantages}\label{app:tw}
\paragraph{The controlled comparison.}
Fix $\mathcal F$ as in Proposition~\ref{prop:rb}, including the block, all outside actions and the two pools of responses. The video and prompts remain fixed when we exchange draws. For a matching $\sigma$, form track $i$ using row $i$ and column $\sigma(i)$, with score $R_i^\sigma=M_{i,\sigma(i)}$. At $u\in\{t,t+1\}$, let $U_{i,u-1}^\sigma$ score the prefix before $u$ completed by silence. In this task silence holds the last state. Recompute these prefixes on the rematched tracks. With a fixed correction strength $\gamma\in[0,1]$, set
\[
 F_{i,u}^\sigma=R_i^\sigma-\gamma U_{i,u-1}^\sigma,\qquad
 B_{i,u}^\sigma=\operatorname{clip}\!\left(
 \frac{F_{i,u}^\sigma-\bar F_u^\sigma}{s_\sigma+\epsilon},-a_{\max},a_{\max}\right).
\]
Here $\bar F_u^\sigma=n^{-1}\sum_iF_{i,u}^\sigma$ and $s_\sigma$ is the sample standard deviation of the matched \emph{episode} scores. For $s_\sigma=0$ the implementation returns zero. The initial all-silent score is common and cancels on centering. The matched \TW{} run ramps $\gamma$ to one over the first 10\% of updates, with $\epsilon=10^{-6}$ and $a_{\max}=5$ \citep{turnwise}. Once $\gamma=1$, $F$ is the remaining return. Stack the advantages in original response order,
\[
 A^{\mathrm{TW},\sigma}
 =\big((B_{i,t}^\sigma)_{i=1}^n,(B_{\sigma^{-1}(j),t+1}^\sigma)_{j=1}^n\big).
\]
Aligning by response removes changes that simply relabel the vector.

\paragraph{Proof of Corollary~\ref{cor:tw}.}
Write $A^\sigma_{\rm TW}=A^{\mathrm{TW},\sigma}$ and $\bar A_{\rm TW}=(n!)^{-1}\sum_\sigma A^\sigma_{\rm TW}$. For two independent uniform matchings $\sigma,\tau$, expansion of the squared distance gives
\begin{equation}\label{eq:twvar}
 V_{\rm TW}=\frac{1}{2n\,n!}\sum_\sigma \|A^\sigma_{\rm TW}-\bar A_{\rm TW}\|^2
 =\frac{1}{4n(n!)^2}\sum_{\sigma,\tau}\|A^\sigma_{\rm TW}-A^\tau_{\rm TW}\|^2 .
\end{equation}
The double sum is positive exactly when two aligned vectors differ. Proposition~\ref{prop:parts} gives $V_\times=0$ for the same pools. In particular, identical responses within each turn give equality. \hfill$\square$

\paragraph{A sign change after normalization.}
For the preparation component of Table~\ref{tab:two}, the two possible score vectors in row order $(W,P)$ are $(0,0.20)$ and $(0.10,0)$. At 8\,s the prefix correction cancels. The sample standard deviations are $\sqrt{0.02}$ and $\sqrt{0.005}$. The advantages for the same early preparation are
\[
 \frac{0.10}{\sqrt{0.02}+\epsilon}\simeq+0.71,\qquad
 \frac{-0.05}{\sqrt{0.005}+\epsilon}\simeq-0.71 .
\]
Neither value reaches the clipping threshold. The \CC{} contrast stays at $0.05$ in raw preparation units. The comparison concerns the sign and dependence on the matching, since the two rules use different scales.

\paragraph{Scope.}
Under independent draws a baseline determined before a turn has zero expected product with that turn's score gradient. The sample denominator, clipping and turn-wise token averaging in \TW{} change the update. Equation~\eqref{eq:twvar} centers each rule at its own mean and characterizes only the controlled rematching. It is not an estimate of total training variance or a replay of the full \TW{} run.

\subsection{Recovery of the episode policy gradient}\label{app:target}
\paragraph{A row includes one specified response.}
Fix the video, partition and background indices. Let $f_t$ denote the fixed conversion from a response to a submitted action at turn $t$. Under the assumptions of Section~\ref{sec:target}, a fresh sequence has law $\prod_{t=1}^T p_{\theta,t}(Y_t)$. In every cell of row $i$, the responses outside turn $t$ consist of one independent draw at each other turn. This also holds when $i$ or $j$ equals the background index because both entries of the background pair are replaced. For any $y$ of positive probability,
\[
 \E[M_{ij}\mid Y_t^i=y]
 =\E[\Rwd(f_1(Y_1),\ldots,f_t(y),\ldots,f_T(Y_T))]=Q_t(y).
\]
Every other row $\ell\ne i$ uses a different draw at this turn. Its entire score is independent of $Y_t^i$ and has unconditional expectation $J(\theta)$. Averaging across columns and subtracting the other rows therefore gives Eq.~\eqref{eq:conditional}. The same argument with the columns exchanged for the rows applies at $t+1$. For a singleton the one substituted response plays the role of a row. These expectations are over responses and backgrounds, including the actions outside the pair.

\paragraph{The response scores reconstruct the episode gradient.}
Put $\psi_t(y)=\nabla_\theta\log p_{\theta,t}(y)$. With fixed support and the assumed interchange of differentiation and summation, $\E[\psi_t(Y_t)]=\nabla_\theta\sum_y p_{\theta,t}(y)=0$. Conditioning first on $Y_t^i$ gives
\begin{align*}
 \E[A_t^i\psi_t(Y_t^i)]
 &=\E[(Q_t(Y_t)-J(\theta))\psi_t(Y_t)]\\
 &=\E[\Rwd\,\psi_t(Y_t)].
\end{align*}
Each turn belongs to exactly one block. Average over its $n$ draws, then sum over turns. Differentiating the product law yields
\[
 \sum_{t=1}^T\E[\Rwd\,\psi_t(Y_t)]
 =\sum_{y_{1:T}}\Rwd(f_1(y_1),\ldots,f_T(y_T))\nabla_\theta\prod_{t=1}^T p_{\theta,t}(y_t)
 =\nabla_\theta J(\theta).
\]
This result holds for every admissible partition and background index choice. Averaging these choices proves Eq.~\eqref{eq:target}. \hfill$\square$

\paragraph{Limits of the gradient identity.}
If the next prompt includes the preceding response, another row's background can depend on the removed draw. If an action changes later observations, a substituted trajectory may have the wrong distribution. A parameter-dependent retry can likewise change the mapping $f_t$. The training procedure in Algorithm~\ref{alg:credit} takes no derivative through that mapping.

\section{Training procedure, model selection and validity}\label{app:training}
\paragraph{From observed evidence to forecasts.}
We build on Qwen3-VL-8B-Instruct \citep{qwen}. On observed evidence, we minimize supervised token cross-entropy for 790 updates and then optimize episode reward for 45 updates. Both stages update the visual bridge, including Look Back and its gate, and the query and value adapters in the language model (14.37M parameters in total). We then freeze these weights.

We fit the three-path latent world model separately on 23,994 training prefixes using Eq.~\eqref{eq:mix} and freeze it. We initialize the forecast reader from the observed bridge (Appendix~\ref{app:arch}). Only its 6.60M parameters receive updates. For policy optimization before the comparison, we follow the prefix-based credit assignment procedure of \citet{turnwise}.

\paragraph{Matched continuations.}
For each path count, the parent is the checkpoint at step 32 of reader training. The four rules continue independently for 45 steps from that checkpoint with the same training data, trainable parameters and sampling budget. Appendix~\ref{app:matrix} studies \CC{} updates 1, 23 and 45. The constant forecast control averages the same training prefixes, which can include multiple cutoffs per video. The EviBridge transfer reference uses E-RecentHist at update 2,688 with its native decoder.

\begin{table}[htbp]
\centering\small
\caption{\textbf{Budget for the 8B reader continuation.} A sampled position is an opportunity to emit one response on one track. Counts of retries and nonzero advantages refer to training, independently of submitted test actions.}
\label{tab:budget}
\begin{tabular*}{.96\textwidth}{@{\extracolsep{\fill}}lr@{}}
\toprule
Quantity & Value\\\midrule
Learning rate / parent KL weight & $2\times10^{-5}\;/\;0.1$\\
Updates / video views per update / tracks per view & $45\;/\;32\;/\;4$\\
Training source videos / views & $720\;/\;1,440$\\
Development source videos / views & $240\;/\;480$\\
Sampled tracks / response positions & $5,760\;/\;101,040$\\
Training retry positions / nonzero advantages & $5,490\;/\;9,296$\\
Updated parameters & Forecast reader only\\\bottomrule
\end{tabular*}
\end{table}

\paragraph{Source grouping.}
We keep each video and its speed-altered copy in the same split and count the pair as one source. This prevents overlap between training and development sources during continuation. We cannot establish disjointness from all earlier backbone or predictor training data.

\begin{table}[htbp]
\centering\small
\caption{\textbf{8B development results.} There are 8,609 decision opportunities per evaluation. The invalid column counts first attempts. The unrepaired configuration fails output checks. Checkpoint selection compares only the four audited continuation rows.}
\label{tab:dev}
\begin{tabular*}{.96\textwidth}{@{\extracolsep{\fill}}lrrl@{}}
\toprule
Evaluation & Overall & First invalid & Handling\\\midrule
Parent, answer history &76.71&0& No retry needed\\
Parent, answer history removed &76.60&277& Unrepaired\\
Parent, answer history removed &76.59&277& One retry\\\midrule
\CC{} step 8 &76.75&275& One retry\\
\CC{} step 16 &77.23&292& One retry\\
\CC{} step 32 &77.52&316& One retry\\
\CC{} step 45 &77.53&348& One retry\\\bottomrule
\end{tabular*}
\end{table}

\paragraph{Protocol sensitivity.}
Removing answer history raises the number of invalid first attempts on development from zero to 277. Retrying those outputs lowers the score by less than 0.01 points. We report both scores and first-attempt failures because a nearly unchanged score can hide frequent retries.

\paragraph{Selecting the checkpoint.}
The highest audited development score among updates 8, 16, 32 and 45 selects update 45. Its lead over update 32 is 0.01 points. On the 1,000-episode evaluation, the parent with answer history scores 74.36. Omitting them and allowing one retry raises this to 77.10 at the same weights. The two changes enter together. With this protocol fixed, first-attempt invalid outputs increase from 811 to 1,024 of 19,109 decisions after \CC{} training (4.24\% to 5.36\%). Both runs pass the format checks after retry. The cost of the change includes 213 additional retry requests.

\section{Forecast and credit ablations}\label{app:controls}
\subsection{Training and readout at a fixed slot count}
\paragraph{Initialization and controls.}
Current-evidence training gives 76.68, the common starting point for the matched readers. Bypassing forecasts after \CC{} returns the same score, consistent with updating only the reader.

\paragraph{From a single prediction to a mixture.}
We train the one-path and three-path predictors separately. The readers have the same nine positions and update budgets. The single path leads by 0.13 points at the parent and by 0.13 after \TW{}. With \CC{}, the three-path reader leads by 0.05 points before pooling. Only the comparison between the two three-path columns in Table~\ref{tab:creditrules} holds all weights fixed. For a single path the weighted average returns that path unchanged.

\paragraph{Holding the readout fixed across training rules.}
Solo leads \CC{} by 0.16 points with one path. With three paths, \CC{} leads Solo and Diagonal both before and after pooling. MeanRead changes the \TW{} score by $-0.02$ points and the \CC{} score by $+0.22$. As a result, the gap between these rules grows from 0.29 to 0.54 points. Pooling changes the input to attention at inference. Averaging over adjacent actions changes the credit used to train the reader. These operations act at different stages, so a gain from one need not imply a gain from the other.

\begin{table}[!htbp]
\caption{\textbf{Where the change from one path to three occurs.} Each cell is the contribution of an episode type to the difference in FuGIBench Overall after \CC{} training. We sum the per-episode score changes within each type and divide by all 1,000 episodes. The first two rows add to the third before rounding. Pooling adds less than 0.01 points on handovers.}
\label{tab:open}
\centering\small
\begin{tabular*}{.98\textwidth}{@{\extracolsep{\fill}}lrrrr@{}}
\toprule
Contrast & Handover (600) & Long wait (200) & Cancelled (200) & Total\\\midrule
Three separate paths minus one & $+0.09$ & $0.00$ & $-0.04$ & $+0.05$\\
MeanRead minus separate paths & $<0.01$ & $+0.05$ & $+0.16$ & $+0.22$\\\midrule
MeanRead minus one path & $+0.10$ & $+0.05$ & $+0.12$ & $+0.27$\\\bottomrule
\end{tabular*}
\end{table}
Compared with one trained path, the pooled system improves 26 episode scores, lowers 19 and ties on 955. Table~\ref{tab:open} shows two different effects on cancellations. Keeping the three predictions separate gives a small negative contribution, while changing the readout of the same three-path system reverses that contribution. This breakdown describes the evaluated episodes. It does not assign specific meanings to the latent paths.

\paragraph{Pooling across paths.}
MeanRead replaces content at horizon $h$ with two averages
\begin{equation}\label{eq:meanread}
 \bar\mu_h=\sum_k\pi_k\mu_{kh},\qquad
 \bar\rho_h=\sum_k\pi_k\rho_{kh}.
\end{equation}
We copy both means into all positions at that horizon, preserving path identities and attention priors.

\begin{table}[htbp]
\caption{\textbf{Changing only the readout.} Each row uses the same 8B \CC{} weights. Pooling uses Eq.~\eqref{eq:meanread}. The last column gives the change from bypassing the forecast update.}
\label{tab:diagnostics}
\centering\small
\begin{tabular*}{.69\textwidth}{@{\extracolsep{\fill}}lrr@{}}
\toprule
Forecast input & Overall & Change\\\midrule
Disabled & 76.68 & Reference\\
Uniform mean & 77.93 & $+1.25$\\
Separate paths (training interface) & 77.95 & $+1.27$\\
Most probable path & 77.98 & $+1.29$\\
Pool visual features only & 78.08 & $+1.40$\\
Pool features and states & \textbf{78.18} & $+1.49$\\\bottomrule
\end{tabular*}
\end{table}
\paragraph{Mixing weights and content.}
In Table~\ref{tab:diagnostics}, the uniform control uses $1/3$ in place of $\pi_k$ in Eq.~\eqref{eq:meanread}. The most probable path control copies the predictions from $\arg\max_k\pi_k$. Visual pooling replaces only $\mu_{kh}$. Scores are 77.93, 77.98 and 78.08, respectively. Adding state pooling to visual pooling yields 78.18.

\paragraph{Training and pooling.}
With the three-path reader fixed within each row of Table~\ref{tab:creditrules}, pooling adds 0.19 points for the parent, 0.10 for Diagonal and 0.13 for Solo. The largest change occurs after \CC{} training. In that comparison, 0.16 of the 0.22 points come from cancellations (Table~\ref{tab:open}).

\subsection{History, readout and video-specific evidence}\label{app:interaction}
\paragraph{History under all three readouts.}
Table~\ref{tab:backahead} removes one module at a time from the final pooled reader. Below we show the full set of interventions, holding the checkpoint and the 1,000 videos fixed. The gain from history depends on how forecast content enters attention.
\begin{center}
\begin{tabular*}{.75\textwidth}{@{\extracolsep{\fill}}lrrr@{}}
\toprule
History attention & Forecasts off & Separate paths & MeanRead\\\midrule
Off &76.74&77.97&77.86\\
On &76.68&77.95&\textbf{78.18}\\\midrule
Gain from history &$-0.06$&$-0.02$&$+0.31$\\\bottomrule
\end{tabular*}
\end{center}
\paragraph{Comparing history gains.}
For episode $e$, write $u_e(i,j)$ for Overall in points with history switch $i\in\{0,1\}$ and readout $j$ (bypass, separate or pooled). Bypassing history attention retains the observed tokens. Disabling forecasts zeros the residual in Eq.~\eqref{eq:cap}. The gain from history is $h_e(j)=u_e(1,j)-u_e(0,j)$. For two readouts $j,j'$ we estimate
\[
 \Delta(j,j')=\frac{1}{1000}\sum_{e=1}^{1000}\big[h_e(j)-h_e(j')\big].
\]
This contrast uses the same four outputs for each episode, changing the history switch and the readout in turn.

\begin{table}[htbp]
\centering\small
\caption{\textbf{Paired comparisons on FuGIBench.} All differences use unrounded scores. The first group compares readers trained with equal budgets. The middle group changes the readout after \CC{} training. The last group holds the three-path readout fixed within each comparison.}
\label{tab:crosspool}
\begin{tabular*}{.80\textwidth}{@{\extracolsep{\fill}}lr@{}}
\toprule
Contrast & Difference in points\\\midrule
Visual forecasts vs.\ past observations & $+1.02$\\
Visual and state vs.\ visual forecasts & $-0.41$\\\midrule
$\Delta(\text{pooled},\text{off})$ & $+0.37$\\
$\Delta(\text{pooled},\text{separate})$ & $+0.33$\\\midrule
\CC{} vs.\ Diagonal, separate & $+0.09$\\
\CC{} vs.\ Solo, separate & $+0.05$\\
\CC{} vs.\ \TW{}, MeanRead & $+0.54$\\\bottomrule
\end{tabular*}
\end{table}

\paragraph{Removing the explicit state input during training.}
The past reader (76.48) and visual forecast reader (77.50) both receive zero state vectors during training and evaluation. Both use the same initialization, nine positions and 32 training steps. The visual reader uses features and priors from the same frozen three-path predictor as the joint reader (77.10). The predictor still learned from state labels. The comparison holds the explicit state input fixed while changing the source and temporal encoding of the slots. The joint reader gains $0.62$ points over the past reader and starts the matched continuations. We have no corresponding continuation of the visual reader.

\paragraph{Exchanging forecasts across videos.}
We keep the receiving video fixed and supply predictions from another video at the same elapsed time. In each shuffle, 129 of 19,109 decision times lack another video at that time and use an earlier prediction. The two scores are 77.90 and 77.82. For each episode we subtract the mean of its two shuffled scores from its original score. Table~\ref{tab:inputcontrols} reports the resulting paired contrast. It conditions on these two assignments. The shuffled mean (77.86) remains well above bypass (76.68).

\paragraph{Controlling the information in the slots.}
The constant and time-only controls in Appendix~\ref{app:arch} retain the observed video in the query, gate and residual stream. Although the same constant predictions are used on every video, a hand and a tool can still assign different weights to those slots. In Table~\ref{tab:inputcontrols}, replacing predictions by their training average preserves much of the advantage over bypass. Shuffled predictions may actively contradict what the reader sees. This can make shuffling more disruptive than removing video-specific content by averaging.

\begin{table}[htbp]
\centering\small
\caption{\textbf{Forecast content and access at fixed weights.} The reference is the pooled 8B reader with history enabled (78.18). The difference is reference minus control, in points. A positive value favors the reference. State pooling alone retains distinct visual predictions.}
\label{tab:inputcontrols}
\begin{tabular*}{.80\textwidth}{@{\extracolsep{\fill}}lrr@{}}
\toprule
Control & Overall & Difference\\\midrule
Bypass the update &76.68&$+1.49$\\
Mean of two video shuffles &77.86&$+0.32$\\
Means by elapsed time &77.88&$+0.30$\\
Constant training means &78.13&$+0.05$\\
Aligned pooled forecasts &78.18&Reference\\\midrule
Visual input only &77.97&$+0.21$\\
State input only &78.02&$+0.15$\\
Pool states only &78.04&$+0.13$\\\midrule
One mean query &77.96&$+0.21$\\
Queries before history attention &78.15&$+0.03$\\
One second only &78.01&$+0.17$\\
One and two seconds &77.98&$+0.20$\\\bottomrule
\end{tabular*}
\end{table}

\paragraph{Content, queries and horizon.}
Here we change inputs at inference without retraining. Zeroing the state input or the visual projection preserves the priors and slot embeddings. The resulting readers beat bypass by $1.28$ and $1.34$ points, respectively. The small loss from hiding state inputs here is consistent with a reader trained to use both channels. The visual-only reader learned with the state channel absent. The two comparisons address different stages of learning. Replacing projected queries by their mean removes spatial variation in the queries. Forming queries before history attention leaves the history residual intact. Neither intervention resolves the mechanism behind the history gain. Restricting keys, values and priors to the retained horizons and renormalizing attention also changes the number of available slots. The horizon comparison thus varies both the available evidence and the number of alternatives.

\subsection{Checking the pairing identities on recorded training data}\label{app:matrix}
\paragraph{Reconstructing recorded advantages.}
The 720 records cover 1,440 video draws and 3,507 stored two-turn matrices from the 8B run. Both $\frac43(r,c)$ and the average of the 24 matched vectors $A^\sigma$ in original draw order reproduce every saved advantage within $10^{-9}$. The mean $V_{\rm diag}(M)$ is $3.88\times10^{-3}$ in squared reward units. In 2,001 matrices (57.06\%) at least one coordinate has variance above $10^{-16}$. Over all matchings and coordinates with $|A^\times_i|>10^{-12}$, we count a reversal when $|A^\sigma_i|>10^{-12}$ and $A^\sigma_i A^\times_i<0$. This occurs in 6.09\% of comparisons. A zero matched advantage stays in the denominator. Stored blocks may omit repeated actions, so these frequencies refer to the saved sample.

\paragraph{The interaction share of pairing variance.}
At each of the four thresholds $\tau\in\{10^{-12},10^{-10},10^{-8},10^{-6}\}$, the same 232 matrices (6.62\%) satisfy $\max_{ij}|E_{ij}|>\tau$. For stored matrices $M_b$ with grand means $\mu_b$ and residuals $E_b$, the fraction of centered energy in interactions is
\begin{equation}\label{eq:share}
 f=\frac{\sum_b\|E_b\|_F^2}{\sum_b\|M_b-\mu_b\one\one^\top\|_F^2}\simeq 3.82\% .
\end{equation}
Summing first gives larger reward contrasts more weight and includes constant matrices without dividing by zero. Using the two coefficients for $n=4$ in Appendix~\ref{app:decomp}, the interaction share of $\sum_b V_{\rm diag}(M_b)$ is therefore
\[
 \frac{(2/27) f}{(1/18)(1-f)+(2/27)f}
 =\frac{4f}{3+f}\simeq 5.03\%.
\]
This is an algebraic consequence of the pooled energy ratio under uniform matching. The remaining $94.97\%$ comes from main effects across all matrices, including those with interactions. These shares describe advantage variance only.

\paragraph{A common neighbor on the same matrices.}
We can evaluate the Solo expression in Eq.~\eqref{eq:closed} algebraically. At $n=4$, Solo assigns coefficient $1/9$ to $\|E_b\|_F^2$, while a uniform matching assigns $2/27$. With the same matrices, the same outside actions and the same normalization per advantage,
\[
 \frac{\sum_b V_{\rm solo}(M_b)}{\sum_b V_{\rm diag}(M_b)}
   =\frac{1/9}{2/27}\,\frac{4f}{3+f}
   =\frac{6f}{3+f}\simeq 7.54\% .
\]
We use the unrounded $f$ before display rounding. This ratio of sums weights blocks by their matching variance. A matrix with only interactions can give Solo \emph{more} variance than matching. The small aggregate ratio follows from the dominance of main effects in the stored sample. The trained Solo reader has its own draws and backgrounds.

\paragraph{From advantages to reader gradients.}
For block $b$ let $g_b^\sigma$ be the vector of reader gradients obtained with matching $\sigma$ and $g_b^\times$ the corresponding full-pairing vector. Hold the block's responses, scores, background and response gradients $\mathcal F_b$ fixed. Applying Proposition~\ref{prop:rb} coordinate by coordinate gives
\begin{equation}\label{eq:blocktrace}
 g_b^\times=\frac{1}{24}\sum_{\sigma\in S_4}g_b^\sigma,\qquad
 T_b=\frac{1}{24}\sum_{\sigma\in S_4}\|g_b^\sigma-g_b^\times\|_2^2
 =\operatorname{tr}\cov_\sigma(g_b^\sigma\mid\mathcal F_b).
\end{equation}
The denominator is 24 because $S_4$ contains every possible matching. Across 73 valid blocks at the three updates specified in Appendix~\ref{app:training}, 41 have nonzero pairing variance. The mean trace is 0.33 in squared gradient units under the recorded scaling, and the mean cosine similarity to full pairing is 0.96. A change in magnitude alone can increase the trace even when the directions coincide. The trace measures conditional dispersion within a block. Estimating a fractional reduction in total variance would also require variation across draws and backgrounds.

\section{Reference systems and training-free transfer}\label{app:transfer}
\subsection{Reference systems and handover scores}\label{app:systems}
\paragraph{Reference systems.}
Tables~\ref{tab:panelF}--\ref{tab:panelP} use the same row order for five general multimodal systems and ten streaming systems. The first group comprises Qwen3-VL \citep{qwen}, Qwen2.5-Omni \citep{omni}, LLaVA-OneVision-2 \citep{llavaov2}, \href{https://gemma.ai/models/gemma-3n/model-card/}{Gemma 3n} and \href{https://huggingface.co/openbmb/MiniCPM-o-2_6}{MiniCPM-o}. The second comprises VideoLLM-Online \citep{online}, Flash-VStream \citep{flashvideo}, Dispider \citep{dispider}, LiveCC \citep{livecc}, MMDuet2 \citep{mmduet2}, VideoChat3 \citep{videochat3}, \href{https://github.com/OpenMOSS/MOSS-Video-Preview}{MOSS-Video}, JoyAI-VL-Interaction \citep{joyaivl}, AURA \citep{auravideo} and ALIVE \citep{alive}. The citations identify model families. ALIVE scores on the three public benchmarks come from the original paper. We use the published E-RecentHist results for EviBridge \citep{evibridge} on FuGIBench. On the public benchmarks we evaluate E-RecentHist with its native decoder (Appendix~\ref{app:training}). We reserve paired comparisons for local runs with matched examples. System scores reflect differences in initialization, training and inference budget.

\begin{table}[htbp]
\centering\small\setlength{\tabcolsep}{3pt}
\caption{\textbf{FuGIBench by metric and episode type.} The final three group scores are conditional means of the complete episode reward. Overall weights targets, long waits and cancellations by $0.6$, $0.2$ and $0.2$. Scores are rounded independently.}
\label{tab:panelF}
\begin{tabular*}{.99\textwidth}{@{\extracolsep{\fill}}lrrrrrrr@{}}
\toprule
Model & $R$ & $P$ & $S$ & Target & Long wait & Cancel & Overall\\\midrule
Qwen3-VL-8B & 21.26 & 0.44 & 91.61 & 4.10 & 89.95 & 46.68 & 29.79\\
Qwen2.5-Omni-7B & 20.46 & 9.82 & 89.48 & 1.44 & 97.69 & 48.57 & 30.12\\
LLaVA-OneVision-2-8B & 20.02 & 0.46 & 99.54 & 0.02 & 100.00 & 49.75 & 29.96\\
Gemma-3n-E4B-it & 5.27 & 16.43 & 21.96 & 4.19 & 14.06 & 19.38 & 9.20\\
MiniCPM-o-2.6 & 1.25 & 10.73 & 36.83 & 4.67 & 11.66 & 19.63 & 9.06\\\midrule
VideoLLM-Online & 20.00 & 0.00 & 100.00 & 0.00 & 100.00 & 50.00 & 30.00\\
Flash-VStream & 20.00 & 0.00 & 100.00 & 0.00 & 100.00 & 50.00 & 30.00\\
Dispider & 20.00 & 0.00 & 100.00 & 0.00 & 100.00 & 50.00 & 30.00\\
LiveCC-7B-Instruct & 3.65 & 0.00 & 99.78 & 0.12 & 58.59 & 49.69 & 21.73\\
MMDuet2 & 20.00 & 0.00 & 99.89 & 0.00 & 100.00 & 49.74 & 29.95\\
VideoChat3 & 0.00 & 0.00 & 99.98 & 0.00 & 50.00 & 49.94 & 19.99\\
MOSS-Video & 2.32 & 5.09 & 67.74 & 4.07 & 26.24 & 25.34 & 12.76\\
JoyAI-VL-Interaction & 20.03 & 0.00 & 99.90 & 0.03 & 100.00 & 50.00 & 30.02\\
AURA & 22.00 & 3.33 & 78.54 & 1.22 & 78.97 & 67.63 & 30.05\\
ALIVE & 18.30 & 0.00 & 97.53 & 0.00 & 95.24 & 48.77 & 28.80\\\midrule
EviBridge, E-RecentHist & 74.06 & 20.77 & 89.52 & 44.50 & 98.35 & 90.56 & 64.48\\\midrule
8B, pooled forecasts & 81.99 & 52.40 & 93.44 & 66.74 & 97.16 & 93.49 & \textbf{78.18}\\
\bottomrule
\end{tabular*}
\end{table}

\paragraph{High silence with low utility.}
A system that always waits earns zero on every target, full credit on long waits and half credit on cancellations. Its weighted score is $0.6(0)+0.2(100)+0.2(50)=30.00$. VideoLLM-Online, Flash-VStream and Dispider have exactly that score profile. MMDuet2 and JoyAI-VL-Interaction are also close to this point. VideoChat3 preserves silence but loses recognition on long waits. LiveCC and the unadapted ALIVE reference also score zero on preparation. AURA recognizes more cancellations, yet its target score stays near one point. For MOSS-Video, some preparation coincides with more activity during waiting.

\paragraph{Recognition and preparation by system.}
Qwen3-VL and LLaVA-OneVision-2 maintain high silence with almost no preparation. Qwen2.5-Omni earns more preparation credit but low target utility, since a sustained preparation interval alone cannot ensure a correct handover. Gemma and MiniCPM-o earn more preparation credit at a substantial cost in silence. The pooled 8B system scores 66.74 on handovers while retaining 97.16 on long waits and 93.49 on cancellations. This is a comparison of systems with different task exposure and output interfaces. EviBridge in Table~\ref{tab:main} provides a task-specific reference. The 8B pooled system gains 13.70 points over that reported result, with the largest component difference in preparation ($52.40$ versus $20.77$).

\paragraph{A paired view of pooling.}
The 0.22-point gain from pooling is concentrated in long waits and cancellations (Table~\ref{tab:open}). One long wait accounts for the entire gain in that group. Among cancellations, nine episodes improve and four decline. Recognition rises from 81.57 to 81.99, while preparation and silence each move by about 0.03 points.

\subsection{Training-free verification on a video prefix}\label{app:verify}
\paragraph{Two readings of the same evidence.}
We use one frozen set of model weights $\theta^\star$ for all three public benchmarks. The three forecasts enter the reader separately. Branches $F$ and $L$ share the native video encoder, language model and learned query and value adapters. Only $F$ adds the bridge, history attention and forecast reader. Some proposals use an intermediate configuration with the bridge and history active and forecasts off. All three configurations use the same weights. Final verification always compares $F$ and $L$.

\paragraph{What changes across tasks.}
The task determines the prompt, candidates and conditions for review (Table~\ref{tab:candidates}). OVO supplies a cutoff. On proactive StreamingBench questions, $L$ proposes a trigger and the branches check weak triggers. On ProactiveVideoQA, $L$ repeatedly selects response times, and the two branches check the text at each trigger. The final training stage updates only the forecast reader, leaving the language adapters fixed (Appendix~\ref{app:training}).

\begin{table}[htbp]
\centering\small
\caption{\textbf{One frozen checkpoint across five decisions.} The two branches review the same pair in both orders. On ProactiveVideoQA (PVQA), text verification leaves each trigger time unchanged.}
\label{tab:candidates}
\begin{tabular*}{\textwidth}{@{\extracolsep{\fill}}lllll@{}}
\toprule
Task & Timing & Incumbent $a_0$ & Alternative $a_1$ & Decision\\\midrule
OVO, live/recall & Given & Mean probabilities & Extra choice from $F$ & Option\\
OVO, forward & Given & Task decoder & Prediction from $L$ & Count or yes/no\\
Stream, other & Given & Selective decoder & Choice from $L$ & Option\\
Stream, proactive & $L$ trigger & Respond now & Wait & Trigger time\\
PVQA & Repeated $L$ triggers & Checked answer & New text from $L$ & Text\\\bottomrule
\end{tabular*}
\end{table}

\paragraph{Ordering the candidates.}
For question $q$ at cutoff $t$, let $a_0=\mathcal G(X_{\le t},q)$ be the task decoder's decision and $a_1=\mathcal C(X_{\le t},q)$ the alternative in Table~\ref{tab:candidates}. Keep $a_0$ when no review is triggered or both candidates coincide. Otherwise present both orders $\pi$ of the pair. Let $j_\pi$ be the position occupied by $a_1$ in order $\pi$. For each branch $m\in\{F,L\}$, map the probability assigned to position $j_\pi$ back to the candidate identity before averaging,
\begin{equation}\label{eq:order}
 s_m=\tfrac12\sum_{\pi\in S_2} p_{m,\theta^\star}\big(j_\pi\mid X_{\le t},q,\pi(a_0,a_1)\big).
\end{equation}
The two orders balance exposure to each position. They require up to four branch evaluations per reviewed pair before reuse, in addition to proposal generation. Shared parameters can induce correlated errors.

\paragraph{A worked example.}
Suppose the assistant should announce when the worker picks up the drill. The worker has only marked the board, yet the trigger proposes answering now. The alternative is to wait. Consider the following illustrative probabilities of choosing the \emph{first} option,
\[
\begin{array}{lccc}
 & (\text{Answer},\text{Wait}) & (\text{Wait},\text{Answer}) & \text{Aligned support for waiting}\\
 F & 0.20 & 0.84 & ((1-0.20)+0.84)/2=0.82\\
 L & 0.26 & 0.78 & ((1-0.26)+0.78)/2=0.76 .
\end{array}
\]
Waiting is second in the first ordering, so its probability is one minus the displayed probability. In the reverse ordering we use the displayed probability directly. The mean support is $0.79$, and even the smaller support is $0.76$. The assistant defers the answer without looking past the current frame.

\paragraph{Agreement and strength of preference.}
Write $\bar s=(s_F+s_L)/2$ and $\delta=|s_F-s_L|/2$. Since the smaller support is $\bar s-\delta$, Eq.~\eqref{eq:verify} is equivalent to
\[
 \bar s\geq\eta\qquad\text{and}\qquad \bar s-\delta>\tfrac12.
\]
A strong preference in one branch cannot override an objection from the other. For example, $(0.92,0.48)$ reaches the mean threshold of $0.70$ but leaves $a_0$ in place. The pair $(0.63,0.65)$ agrees but falls short of the threshold.

\paragraph{Three distinct averages.}
MeanRead pools predicted features and state probabilities \emph{before} attention on FuGIBench (Eq.~\eqref{eq:meanread}). The OVO choice decoder instead averages each option's probability \emph{across branches} after softmax and label alignment. Finally, Eq.~\eqref{eq:order} averages support for one of two decisions across presentation orders. This last step can compare sentences and timing decisions even when no original answer options exist.

\subsection{Choice benchmarks and the task decoders}\label{app:choice}
\begin{table}[htbp]
\centering\small\setlength{\tabcolsep}{3pt}
\caption{\textbf{Choice benchmarks by task family.} OVO averages three family scores. For our model and EviBridge, StreamingBench accuracy pools 2,498 live, 999 multi-source and 1,000 context questions. Superscripts on the totals identify published results for each benchmark, including the corresponding family scores.}
\label{tab:panelO}
\begin{tabular*}{.99\textwidth}{@{\extracolsep{\fill}}lrrrrrrrr@{\hspace{4pt}}}
\toprule
&\multicolumn{4}{c}{OVO-Bench}&\multicolumn{4}{c}{StreamingBench}\\
\cmidrule(lr){2-5}\cmidrule(lr){6-9}
Model & Live & Recall & Forward & All & Live & Multi & Context & All\\\midrule
Qwen3-VL-8B & 65.50 & 45.10 & 52.00 & 54.20\rlap{\textsuperscript{a}} & 82.00 & 49.00 & 46.60 & 66.80\rlap{\textsuperscript{a}}\\
Qwen2.5-Omni-7B & 75.36 & 49.36 & 47.17 & 57.30 & 83.15 & 58.96 & 38.50 & 67.85\\
LLaVA-OneVision-2-8B & 73.23 & 50.72 & 43.19 & 55.71 & 80.50 & 56.96 & 39.30 & 66.11\\
Gemma-3n-E4B-it & 71.10 & 52.62 & 43.98 & 55.90 & 77.30 & 51.95 & 35.20 & 62.31\\
MiniCPM-o-2.6 & 71.74 & 53.99 & 50.03 & 58.59 & 81.91 & 56.36 & 36.50 & 66.13\\\midrule
VideoLLM-Online & 25.42 & 22.91 & 20.03 & 22.79\rlap{\textsuperscript{b}} & 36.00 & 28.50 & 26.60 & 32.50\rlap{\textsuperscript{a}}\\
Flash-VStream & 28.40 & 27.40 & 45.10 & 33.60\rlap{\textsuperscript{a}} & 23.20 & 26.00 & 24.10 & 24.00\rlap{\textsuperscript{a}}\\
Dispider & 54.60 & 36.10 & 34.70 & 41.80\rlap{\textsuperscript{a}} & 67.60 & 35.70 & 33.60 & 53.10\rlap{\textsuperscript{a}}\\
LiveCC-7B-Instruct & 67.29 & 52.15 & 49.39 & 56.28 & 81.31 & 52.25 & 32.00 & 63.89\\
MMDuet2 & 67.58 & 50.20 & 41.53 & 53.10 & 80.46 & 55.86 & 34.10 & 64.69\\
VideoChat3 & 72.70 & 51.90 & 51.80 & 58.80\rlap{\textsuperscript{a}} & 83.90 & 52.10 & 47.30 & 68.70\rlap{\textsuperscript{a}}\\
MOSS-Video & 73.34 & 70.24 & 60.49 & 68.02 & 75.02 & 49.65 & 31.10 & 59.62\\
JoyAI-VL-Interaction & 73.90 & 55.00 & 52.80 & 60.60\rlap{\textsuperscript{a}} & 81.70 & 55.00 & 44.30 & 67.40\rlap{\textsuperscript{a}}\\
AURA & 79.80 & 60.40 & 55.80 & 65.30\rlap{\textsuperscript{a}} & 83.20 & 62.00 & 59.00 & 73.10\rlap{\textsuperscript{a}}\\
ALIVE & 79.60 & 72.50 & 54.60 & 68.90\rlap{\textsuperscript{a}} & 86.50 & 65.40 & 60.40 & 76.00\rlap{\textsuperscript{a}}\\\midrule
EviBridge & 51.29 & 29.68 & 39.66 & 40.21 & 64.97 & 49.35 & 35.20 & 54.88\\\midrule
Ours &81.57&77.36&54.99&71.31&86.83&65.57&62.30&76.65\\
\bottomrule
\end{tabular*}
\par\smallskip\noindent{\footnotesize\textsuperscript{a}\,Reported in Table~2 of \citet{alive}.\qquad\textsuperscript{b}\,Reported in Table~3 of \citet{past}.}
\end{table}

\paragraph{Aggregation.}
OVO-Bench gives equal weight to live perception (six tasks), backward tracing (three) and forward response (three). We score 3,035 entries from 1,640 source examples. For VideoLLM-Online, the OVO scores are three-seed averages from Table~3 of \citet{past}.

For our StreamingBench runs, three media exclusions leave 4,497 questions. We group misleading and anomaly context understanding (MCU and ACU) under context. In live, multi-source and context order, EviBridge answers $(1{,}623,493,352)$ questions correctly and our model answers $(2{,}169,655,623)$ correctly. Pooling the counts gives $2{,}468/4{,}497$ (54.88\%) and $3{,}447/4{,}497$ (76.65\%), respectively. We retain the published totals for external results. In particular, the scores of 32.50 for VideoLLM-Online and 53.10 for Dispider are those reported in Table~2 of \citet{alive}. Reweighting their family scores by our question counts gives different totals.

\paragraph{Differences across task families.}
The largest gap between our model and reported ALIVE on OVO is in recall (77.36 vs.\ 72.50). Their forward scores are much closer (54.99 vs.\ 54.60). In fact, MOSS-Video scores 60.49 on forward response. A stronger overall score can therefore coexist with weaker anticipation on this family.

On StreamingBench the largest gap is on context questions (62.30 vs.\ 60.40 for ALIVE). That family contributes 1,000 of 4,497 answers. A one-point change there moves overall accuracy by 0.22 points, compared with 0.56 for a one-point change on the 2,498 live questions.
\paragraph{Choice generation.}
For each rotation of the options, map the resulting probabilities back to their original labels. Let $p_F(a)$ and $p_L(a)$ denote aligned option probabilities. The OVO choice decoder selects $\arg\max_a (p_F(a)+p_L(a))/2$. On forward tasks we retain the count or binary decoder. The selective rule (Full2+) starts from a full-branch answer, uses rotations and checks from the current-evidence and adapter branches, then limits replacements. On StreamingBench a replacement must lead in the combined distribution and either be consistent across rotations or lead the original by at least 0.05. This decision margin is distinct from the agreement test in Eq.~\eqref{eq:verify} and the residual scale in Eq.~\eqref{eq:cap}.

\paragraph{Replaying answer choices.}
We specified selective revision before the OVO run and chose probability averaging from 16 rules explored on saved OVO outputs. For three separate paths, selective revision gains 2.47 points over direct decoding on OVO. Switching from revision to averaging changes OVO by $+0.19$ and StreamingBench by $-0.04$. Removing the language-adapter check lowers the selective OVO score from 70.58 to 70.17. Removing only the current-evidence check gives 70.61. These contrasts reuse candidates and exclude their generation cost.

\subsection{Revising forward predictions and answer choices on OVO-Bench}\label{app:ovo}
We separate two decisions. For the 1,567 forward queries, the task decoder proposes a count or a binary answer and $L$ proposes an alternative. For the 1,468 live and recall questions, we start with the mean option probabilities. Holding the forward check fixed lets us compare four ways to review the remaining choices.

\begin{table}[htbp]
\centering\small
\caption{\textbf{OVO-Bench with separate forecast paths.} The first three rows compare decoders. Forward verification keeps the mean choice decoder. Each of the final four rows independently extends that same forward check to choice questions. Bold marks the rule selected on public data.}
\label{tab:ovostages}
\begin{tabular*}{.98\textwidth}{@{\extracolsep{\fill}}llrr@{}}
\toprule
Decision procedure & Change on choice questions & One path & Three paths\\\midrule
Direct & Use the generated answer &68.12&68.11\\
Selective & Revise selected answers &70.46&70.58\\
Mean option probability & Average aligned probabilities &70.74&70.76\\\midrule
Forward verification & Retain the mean choice &71.21&71.23\\\midrule
Expanded candidate set & Review an independent $L$ choice &71.22&71.25\\
Option rotation & Rotate labels to review the $L$ choice &71.21&71.23\\
Extra full-branch candidate & Review an independent $F$ choice &\textbf{71.28}&\textbf{71.31}\\
Joint temporal check & Review the $L$ choice on two frame sets &71.26&71.28\\\bottomrule
\end{tabular*}
\end{table}

\paragraph{Four alternatives for reviewing choices.}
The expanded and full-branch rules compare the incumbent with the corresponding branch's answer to the original question. We check disagreements in both orders with Eq.~\eqref{eq:verify}. Rotation instead cycles the full option list, aligns the labels and averages each branch's relative support for the alternative within the pair. The joint rule averages each branch's support across the original frames and a second temporal sample when available. All frames respect the same cutoff.

\paragraph{Query times are supplied.}
OVO specifies each cutoff, including the sequence of cutoffs for forward tasks. REC asks how many instances of an action have occurred so far. SSR tests whether a specified step has occurred. CRR tests whether the prefix already contains enough evidence to answer. At each prescribed time the branches review a count or binary judgment. No separate trigger selects a response time.

\paragraph{Forward decisions account for most of the change.}
With three paths, forward verification repairs 35 errors and introduces seven. Correct REC counts rise from 195 to 210 and correct SSR judgments from 445 to 458. CRR stays at 149. Equal weighting across task families gives a gain of 0.47 points over the mean choice decoder. The extra $F$ candidate changes three choices, two for the better, adding 0.07 points. Together these changes add 0.54 points (Table~\ref{tab:ovostages}).

\subsection{StreamingBench answer and timing decisions}\label{app:stream}
\begin{table}[htbp]
\centering\small
\caption{\textbf{StreamingBench answer and timing checks.} Proactive output (PO) requires correct timing and content. The last four rows vary the extra answer on other questions and the timing check on PO independently at fixed \CC{} weights.}
\label{tab:routes}
\begin{tabular*}{.99\textwidth}{@{\extracolsep{\fill}}lrrrr@{}}
\toprule
Configuration & Other / 4,247 & PO / 250 & Total / 4,497 & Accuracy\\\midrule
Parent, direct &3,239&49&3,288&73.12\\
\CC{}, direct &3,229&45&3,274&72.80\\
Parent, initial shared routing &3,275&165&3,440&76.50\\
\CC{}, initial shared routing &3,275&165&3,440&76.50\\\midrule
Selective decoder &3,277&165&3,442&76.54\\
Extra answer candidate only &3,280&165&3,445&76.61\\
Timing check only &3,277&167&3,444&76.58\\
Both checks &3,280&167&3,447&76.65\\\bottomrule
\end{tabular*}
\end{table}

\paragraph{Timing versus content.}
In the initial routing strategy, $L$ triggers and $F$ answers proactive questions. The parent and trained reader tie overall, yet each solves seven questions the other misses. Switching the trained reader to selective decoding corrects six non-PO answers and loses four. Relative to direct decoding, the selective system adds 168 successes, 120 on PO, for a gain of 3.74 points (Table~\ref{tab:routes}).

\paragraph{Widening the choice set.}
On non-PO questions, the selective and probability-averaged choices differ on 76 items. Asking $L$ to answer the original question separately gives 338 disagreements with the selective decoder. For each disagreement we compare the two choices in both orders. Equation~\eqref{eq:verify} accepts five changes, four of which repair errors. The three net gains come from changing content alone.

\paragraph{Waiting for another observation.}
Branch $L$ tests once per second whether the requested event has occurred. If its first affirmative decision has probability below 0.70, we compare responding now with waiting. This trigger threshold determines eligibility. A separate application of Eq.~\eqref{eq:verify} determines whether to defer. Of 33 weak triggers, three are deferred. Once triggered, $F$ generates the answer, respecting any phrase explicitly requested in the question. Correct timing rises from 168 to 170 and joint successes from 165 to 167. Early answers fall from 53 to 51, with seven late and 22 missing in both settings. The timing and content checks act on disjoint subsets, so their gains add exactly to five answers, or $0.11$ points.

\paragraph{Voting with an additional temporal view.}
With equal weights, sampling near visual changes versus uniformly scores 70.44 vs.\ 69.98 on OVO and 75.12 vs.\ 75.18 on StreamingBench. Against selective decoding on StreamingBench, temporal sampling corrects 45 errors but introduces 109. Stricter agreement narrows the gap (76.21 temporal, 76.25 uniform).

\subsection{Timing and answer verification on ProactiveVideoQA}\label{app:pvqa}
\begin{table}[htbp]
\centering\small\setlength{\tabcolsep}{3pt}
\caption{\textbf{ProactiveVideoQA by domain.} We average PAUC $\times 100$ at $\omega=0.5$ equally across four domains. Our model selects response times and generates and checks the replies. The published ALIVE scores \citep{alive} may use a different judge.}
\label{tab:panelP}
\begin{tabular*}{.99\textwidth}{@{\extracolsep{\fill}}lrrrrr@{}}
\toprule
Model & WEB & EGO & TV & VAD & Mean\\\midrule
Qwen3-VL-8B & 55.70 & 44.30 & 38.60 & 33.20 & 43.00\\
Qwen2.5-Omni-7B & 25.34 & 25.19 & 35.47 & 25.00 & 27.75\\
LLaVA-OneVision-2-8B & 32.53 & 26.30 & 32.25 & 27.03 & 29.53\\
Gemma-3n-E4B-it & 38.62 & 33.37 & 45.62 & 26.56 & 36.04\\
MiniCPM-o-2.6 & 25.00 & 25.00 & 31.32 & 25.00 & 26.58\\\midrule
VideoLLM-Online & 25.90 & 25.00 & 18.30 & 25.00 & 23.60\\
Flash-VStream & 42.64 & 42.01 & 32.36 & 17.36 & 33.59\\
Dispider & 40.71 & 41.15 & 38.87 & 14.51 & 33.81\\
LiveCC-7B-Instruct & 29.90 & 41.21 & 28.12 & 25.58 & 31.20\\
MMDuet2 & 53.30 & 33.60 & 43.40 & 28.90 & 39.80\\
VideoChat3 & 39.60 & 32.30 & 39.60 & 38.90 & 37.60\\
MOSS-Video & 45.68 & 40.63 & 35.87 & 20.90 & 35.77\\
JoyAI-VL-Interaction & 39.40 & 25.80 & 25.40 & 24.50 & 28.80\\
AURA & 36.40 & 42.10 & 24.50 & 24.80 & 32.00\\
ALIVE & 61.60 & 54.30 & 53.20 & 37.10 & 51.60\\\midrule
EviBridge &41.35&20.50&33.51&16.92&28.07\\\midrule
\textbf{Ours} &62.01&51.76&54.59&40.70&\textbf{52.27}\\
\bottomrule
\end{tabular*}
\end{table}

\paragraph{Evaluation.}
ProactiveVideoQA \citep{pvqa} evaluates a sequence of open-ended replies per question. We score 1,427 questions with 3,510 annotated reply windows. Kimi K2.6 judges the text. We compute PAUC at $\omega=0.5$ and average over web (WEB), egocentric (EGO), television (TV) and surveillance (VAD) videos with equal weights. We chose the decoding rules on public data. The judge for the published ALIVE results may differ from ours.

\paragraph{Timing and content from the same weights.}
Each time $L$ triggers, $F$ drafts a reply using the video up to that instant. On WEB we check visual details against the subject of the question and local crops. On EGO we check whether the action is complete, ongoing or ambiguous. On TV and VAD we use the draft directly. This gives the incumbent $a_0$. Branch $L$ proposes a second reply $a_1$ from the same prefix. Equation~\eqref{eq:verify} can replace the text while leaving its timestamp fixed.

\paragraph{Variation across domains.}
Our model produces 16,359 replies and scores 52.27 on average (Table~\ref{tab:panelP}). Its highest score is on WEB (62.01) and its lowest on VAD (40.70). Relative to published ALIVE scores, our model scores higher on WEB, TV and VAD and lower on EGO (51.76 vs.\ 54.30). These system comparisons combine timing and answer quality. Moving a trigger also changes the frames available to answer the question.

\subsection{Path count under the final decision rules}\label{app:paths}
We compare a one-path predictor with a three-path predictor under each task's final decision rule (Table~\ref{tab:paths}). Pooling leaves a single path unchanged. The first row isolates path count, and the second combines the change of path count with pooling. The last two rows hold candidate rules and thresholds fixed within each task. ProactiveVideoQA has no corresponding one-path evaluation.

\begin{table}[htbp]
\centering\small
\caption{\textbf{One versus three paths after \CC{} training.} Each entry is a system score in points. The final column reports paired differences computed before rounding.}
\label{tab:paths}
\begin{tabular*}{.89\textwidth}{@{\extracolsep{\fill}}lrrr@{}}
\toprule
Task and inference rule & One path & Three paths & Difference\\\midrule
FuGIBench, separate &77.90&77.95&$+0.05$\\
FuGIBench, pooled &77.90&78.18&$+0.27$\\
OVO-Bench &71.28&71.31&$+0.03$\\
StreamingBench &76.65&76.65&$0.00$\\\bottomrule
\end{tabular*}
\end{table}

\paragraph{Where the decisions differ.}
On OVO-Bench, the three-path reader gains four correct entries and loses one. Live perception stays at 81.57, recall moves from 77.47 to 77.36 and forward response rises from 54.80 to 54.99. On StreamingBench, three gains and three losses cancel. Counts for the Real, Omni, SQA and PO groups are $(2170,954,156,167)$ with one path and $(2169,956,155,167)$ with three. The choice of decoder has a larger observed effect than path count on both benchmarks.

\begin{figure}[p]
\centering
\expandafter\def\csname lbname@Ours\endcsname{Ours}
\expandafter\def\csname lbname@ALIVE\endcsname{ALIVE}
\expandafter\def\csname lbname@AURA\endcsname{AURA}
\expandafter\def\csname lbname@VideoChat3\endcsname{Video\\Chat3}
\expandafter\def\csname lbname@Qwen3-VL-8B\endcsname{Qwen3\\VL-8B}
\expandafter\def\csname lbname@MOSS-Video\endcsname{MOSS\\Video}
\expandafter\def\csname lbname@MMDuet2\endcsname{MM\\Duet2}
\expandafter\def\csname lbname@JoyAI-VL-Interaction\endcsname{JoyAI-VL\\Interact.}
\expandafter\def\csname lbname@Gemma-3n-E4B-it\endcsname{Gemma\\3n-E4B}
\expandafter\def\csname lbname@Qwen2.5-Omni-7B\endcsname{Qwen2.5\\Omni-7B}
\expandafter\def\csname lbname@LiveCC-7B-Instruct\endcsname{LiveCC\\7B}
\expandafter\def\csname lbname@LLaVA-OneVision-2-8B\endcsname{LLaVA\\OV2-8B}
\expandafter\def\csname lbname@MiniCPM-o-2.6\endcsname{MiniCPM\\o-2.6}
\expandafter\def\csname lbname@Dispider\endcsname{Dispider}
\expandafter\def\csname lbname@EviBridge\endcsname{Evi\\Bridge}
\expandafter\def\csname lbname@Flash-VStream\endcsname{Flash\\VStream}
\expandafter\def\csname lbname@VideoLLM-Online\endcsname{VideoLLM\\Online}
\begin{tikzpicture}[paper]
\newcommand{\lbpanel}[6]{%
 \begin{scope}[shift={(0,#1)}]
  \node[hd] at (0,2.328) {(#2)\enspace #3};
  \node[anchor=east] at (16.27,2.328) {\textcolor{sea}{\textbf{+#4}}\enspace vs.\ \textcolor{azure}{#5}};
  \foreach \tick in {0,40,80}{
    \node[note,anchor=east] at (.335,.023*\tick) {\tick};
    \ifnum\tick>0
      \draw[draw=ashbar,line width=.38pt,dash pattern=on 1.15pt off 1.8pt]
        (.48,.023*\tick)--(16.30,.023*\tick);
    \fi}
  \foreach \sys/\score [count=\rank from 0] in {#6}{
   \begin{scope}[shift={({.95+.93*\rank},0)}]
    \ifcase\rank
     \def\barcol{sea}\def\namecol{sea}\def\nweight{\bfseries}\def\numbercol{white}
    \or
     \def\barcol{azure}\def\namecol{azure}\def\nweight{\bfseries}\def\numbercol{white}
    \else
     \def\barcol{ashbar}\def\namecol{ink}\def\nweight{}\def\numbercol{ink}
    \fi
    \pgfmathsetmacro{\barheight}{.023*\score}
    \fill[\barcol] (-.36,0) -- (-.36,\barheight-.065)
      .. controls ++(0,.046) and ++(-.046,0) .. (-.295,\barheight)
      -- (.295,\barheight) .. controls ++(.046,0) and ++(0,.046) .. (.36,\barheight-.065)
      -- (.36,0) -- cycle;
    \ifdim\barheight pt<.37pt
     \node[text=ink,font=\sffamily\fontsize{7.1}{8}\selectfont] at (0,\barheight+.154) {\score};
    \else
     \node[text=\numbercol,font=\sffamily\fontsize{6.95}{8}\selectfont\nweight] at (0,\barheight-.196) {\score};
    \fi
    \node[anchor=north,align=center,text=\namecol,font=\sffamily\fontsize{6.55}{7.05}\selectfont\nweight]
      at (0,-.116) {\scalebox{.865}[1]{\shortstack[c]{\csname lbname@\sys\endcsname}}};
   \end{scope}}
  \draw[slatebar,line width=.42pt] (.48,0)--(16.30,0);
 \end{scope}}
\lbpanel{17.35}{a}{OVO-Bench}{2.41}{ALIVE}{%
  Ours/71.31,
  ALIVE/68.90,
  MOSS-Video/68.02,
  AURA/65.30,
  JoyAI-VL-Interaction/60.60,
  VideoChat3/58.80,
  MiniCPM-o-2.6/58.59,
  Qwen2.5-Omni-7B/57.30,
  LiveCC-7B-Instruct/56.28,
  Gemma-3n-E4B-it/55.90,
  LLaVA-OneVision-2-8B/55.71,
  Qwen3-VL-8B/54.20,
  MMDuet2/53.10,
  Dispider/41.80,
  EviBridge/40.21,
  Flash-VStream/33.60,
  VideoLLM-Online/22.79}
\lbpanel{13.88}{b}{StreamingBench}{0.65}{ALIVE}{%
  Ours/76.65,
  ALIVE/76.00,
  AURA/73.10,
  VideoChat3/68.70,
  Qwen2.5-Omni-7B/67.85,
  JoyAI-VL-Interaction/67.40,
  Qwen3-VL-8B/66.80,
  MiniCPM-o-2.6/66.13,
  LLaVA-OneVision-2-8B/66.11,
  MMDuet2/64.69,
  LiveCC-7B-Instruct/63.89,
  Gemma-3n-E4B-it/62.31,
  MOSS-Video/59.62,
  EviBridge/54.88,
  Dispider/53.10,
  VideoLLM-Online/32.50,
  Flash-VStream/24.00}
\lbpanel{10.41}{c}{ProactiveVideoQA}{0.67}{ALIVE}{%
  Ours/52.27,
  ALIVE/51.60,
  Qwen3-VL-8B/43.00,
  MMDuet2/39.80,
  VideoChat3/37.60,
  Gemma-3n-E4B-it/36.04,
  MOSS-Video/35.77,
  Dispider/33.81,
  Flash-VStream/33.59,
  AURA/32.00,
  LiveCC-7B-Instruct/31.20,
  LLaVA-OneVision-2-8B/29.53,
  JoyAI-VL-Interaction/28.80,
  EviBridge/28.07,
  Qwen2.5-Omni-7B/27.75,
  MiniCPM-o-2.6/26.58,
  VideoLLM-Online/23.60}
\lbpanel{6.94}{d}{FuGIBench}{13.70}{EviBridge}{%
  Ours/78.18,
  EviBridge/64.48,
  Qwen2.5-Omni-7B/30.12,
  AURA/30.05,
  JoyAI-VL-Interaction/30.02,
  Dispider/30.00,
  Flash-VStream/30.00,
  VideoLLM-Online/30.00,
  LLaVA-OneVision-2-8B/29.96,
  MMDuet2/29.95,
  Qwen3-VL-8B/29.79,
  ALIVE/28.80,
  LiveCC-7B-Instruct/21.73,
  VideoChat3/19.99,
  MOSS-Video/12.76,
  Gemma-3n-E4B-it/9.20,
  MiniCPM-o-2.6/9.06}
\lbpanel{3.47}{e}{Mean across three public benchmarks}{1.24}{ALIVE}{%
  Ours/66.74,
  ALIVE/65.50,
  AURA/56.80,
  VideoChat3/55.03,
  Qwen3-VL-8B/54.67,
  MOSS-Video/54.47,
  MMDuet2/52.53,
  JoyAI-VL-Interaction/52.27,
  Gemma-3n-E4B-it/51.42,
  Qwen2.5-Omni-7B/50.97,
  LiveCC-7B-Instruct/50.46,
  LLaVA-OneVision-2-8B/50.45,
  MiniCPM-o-2.6/50.43,
  Dispider/42.90,
  EviBridge/41.05,
  Flash-VStream/30.40,
  VideoLLM-Online/26.30}
\lbpanel{0.00}{f}{Mean across all four benchmarks}{13.28}{ALIVE}{%
  Ours/69.60,
  ALIVE/56.33,
  AURA/50.11,
  Qwen3-VL-8B/48.45,
  EviBridge/46.91,
  MMDuet2/46.89,
  JoyAI-VL-Interaction/46.71,
  VideoChat3/46.27,
  Qwen2.5-Omni-7B/45.76,
  LLaVA-OneVision-2-8B/45.33,
  MOSS-Video/44.04,
  LiveCC-7B-Instruct/43.28,
  Gemma-3n-E4B-it/40.86,
  MiniCPM-o-2.6/40.09,
  Dispider/39.68,
  Flash-VStream/30.30,
  VideoLLM-Online/27.22}
\end{tikzpicture}
\caption{\textbf{Four benchmarks and two equal-weight means.} Each panel ranks all 17 systems by score. Teal marks our model and blue the runner-up. Gains are in points. Our checkpoint uses separate paths on the three public tasks (a--c) and MeanRead on FuGIBench (d). We compute means and leads before rounding. VideoLLM-Online's OVO score comes from \citet{past}. Training, task exposure and inference budgets differ (Tables~\ref{tab:panelF}, \ref{tab:panelO} and \ref{tab:panelP}).}
\label{fig:panels}
\end{figure}
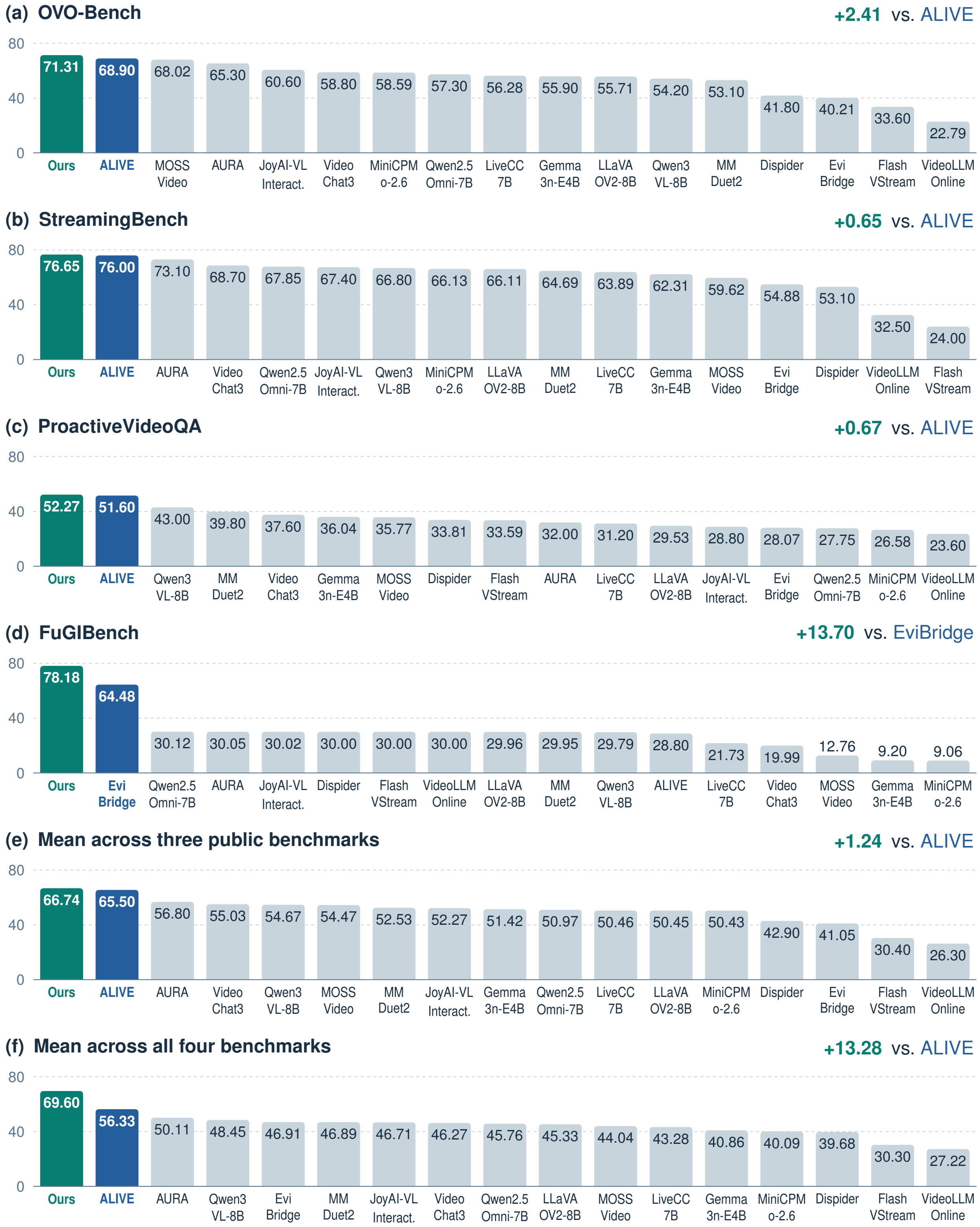

\section{Failure modes illustrated with held trajectories}\label{app:cases}
The following constructed episodes isolate properties of the scoring rule. They are independent of the measured examples used for the numerical results. Each interval denotes the state held for one second. The reference target is response on $[6,8)$ after a preparation opportunity on $[3,6)$. All active decisions name the correct tool except in the final row.

\begin{table}[htbp]
\centering\small
\caption{\textbf{A single revision can erase preparation.} W, P and R denote waiting, preparation and response. A dot carries the preceding state and tool forward. The asterisk marks an initially wrong tool. The last two columns are unit-scale example scores.}
\label{tab:cases}
\begin{tabular*}{.97\textwidth}{@{\extracolsep{\fill}}lccccccccrr@{}}
\toprule
Time from start (s) &0&1&2&3&4&5&6&7& $P$ & $R$\\\midrule
Sustained preparation &W&W&W&P&P&P&R&R&0.30&1.00\\
No update at 4 &W&W&W&P&$\cdot$&P&R&R&0.30&1.00\\
Explicit wait at 4 &W&W&W&P&W&P&R&R&0.10&1.00\\
Response one second early &W&W&W&P&P&R&R&R&0.00&$2/3$\\
Wrong first tool &W&W&W&P$^*$&P&P&R&R&0.30&0.00\\\bottomrule
\end{tabular*}
\end{table}

\paragraph{Preparation without commitment.}
Compare the second and third rows. A silent turn retains the previous decision and earns the full three seconds of lead. A wait at the same cutoff removes the first two seconds from the final run. This is why replacing all future no-updates by explicit waits changes a prefix-based credit baseline. In turn-level analysis, a truncated dialogue must be interpreted with the evaluator's hold rule.

\paragraph{Commitment without timing.}
In the fourth row, starting a response one second early expands the union to three seconds. Two seconds overlap, so alignment is $2/3$. The response also breaks the preparation run before the reference onset. Thus one early action changes two measured quantities. The last row illustrates the reverse separation. The model can prepare throughout the correct window and still receive no recognition credit.

\paragraph{Cancellation and prolonged waiting.}
Now consider an episode in which the worker reaches for an item, then resumes measuring. Returning to waiting promptly avoids spending the rest of the stream active. If the assistant merely stops emitting messages, the held state remains preparation. An evaluation that counted only the number of explicit messages would miss this cost. The distinction matters most on withdrawal. Under the hold rule, two policies that emit the same number of messages can spend different amounts of time active.

\clearpage
\section{Scope and limitations}\label{app:limits}
\paragraph{Observational prediction.}
The predictor learns how a recorded scene unfolds given the video prefix. In Eq.~\eqref{eq:matrix}, \CC{} can exchange candidate actions while holding the observations fixed because the video is prerecorded and subsequent prompts omit earlier responses. This lets us compare the rewards of different decisions on the same sequence. The comparison does not tell us how the scene would have changed had the assistant acted differently.

\paragraph{Forecast specificity.}
At fixed reader weights, forecasts from the current video outperform forecasts shuffled across videos by 0.32 points and averages matched by elapsed time by 0.30 points (Table~\ref{tab:inputcontrols}). Yet replacing all forecasts with a constant training average costs just 0.05 points. Even with constant inputs, the reader's queries and gates still depend on the observed video. The benefit of the forecast update is clear, but the share attributable to scene-specific predictions remains uncertain.

\paragraph{Real-world interaction.}
A worker who sees the assistant reach for a drill may pause or change the request. Such feedback can alter both the next visual cue and the time available to respond. Evaluating a live handover therefore requires measuring how quickly the assistant acts and how it adapts when the worker changes course or cancels the request.

\end{document}